\documentclass[11pt]{article}

\ifdefined\pdftrailerid
  \pdftrailerid{AuditTraceBench-release-v1}
\fi

\usepackage[preprint]{acl}

\usepackage{times}
\usepackage{latexsym}
\usepackage[T1]{fontenc}
\usepackage[utf8]{inputenc}
\usepackage{microtype}
\usepackage{inconsolata}
\usepackage{amsmath}
\usepackage{amssymb}
\usepackage{graphicx}
\usepackage{booktabs}
\usepackage{array}
\usepackage{multirow}
\usepackage{enumitem}
\usepackage{xcolor}
\usepackage{colortbl}
\usepackage{tabularx}
\definecolor{TableHeader}{HTML}{F1F1F1}
\definecolor{TableAccent}{HTML}{E3F3F3}
\definecolor{TableCI}{HTML}{666666}
\newcommand{\ci}[1]{{\scriptsize\textcolor{TableCI}{#1}}}
\makeatletter
\newdimen\ATB@abovesep \ATB@abovesep=\aboverulesep
\newdimen\ATB@belowsep \ATB@belowsep=\belowrulesep
\newcommand{\ATB@band}[2]{\begingroup\color{#1}\hrule\@height#2\endgroup}
\newcommand{\crule}[3]{%
  \noalign{%
    \if\relax\detokenize{#2}\relax\else
      \ATB@band{#2}{\ATB@abovesep}\global\aboverulesep\z@\fi
    \if\relax\detokenize{#3}\relax\else\global\belowrulesep\z@\fi}%
  #1%
  \noalign{%
    \global\aboverulesep\ATB@abovesep\global\belowrulesep\ATB@belowsep
    \if\relax\detokenize{#3}\relax\else\ATB@band{#3}{\ATB@belowsep}\fi}}
\newcommand{\TabL}{\gdef\CT@cell@color{\@tempdimb\z@\global\let\CT@cell@color\relax}}
\newcommand{\TabR}{\gdef\CT@cell@color{\@tempdimc\z@\global\let\CT@cell@color\relax}}
\makeatother
\usepackage{url}
\usepackage{placeins}
\usepackage{multicol}
\hypersetup{
  pdftitle={AuditTraceBench: What Evidence Does an Auditor Need from an Agent Trace?},
  pdfsubject={Claim-conditioned evidence disclosure for agent-trace audits}
}


\newcommand{\modelname}{AuditTraceBench}
\newcommand{\methodname}{QueryAwareAEP}

\title{AuditTraceBench: What Evidence Does an Auditor Need\\
from an Agent Trace?}

\author{
  Yucheng Du\textsuperscript{1}\quad
  Yi Nian\textsuperscript{1}\quad
  Tiankai Yang\textsuperscript{1}\quad
  Xiyang Hu\textsuperscript{2}\quad
  Yue Zhao\textsuperscript{1} \\[4pt]
  {\normalfont\normalsize \textsuperscript{1}University of Southern California\quad
   \textsuperscript{2}Arizona State University}
}

\begin{document}
\maketitle

\setcounter{dbltopnumber}{1}

\begin{abstract}
Auditing agent traces poses a fundamental disclosure dilemma: full traces expose sensitive user and operational data, whereas generic sanitization can strip the exact evidence needed to verify a specific claim. We introduce \modelname{},\footnote{Code and data: \url{https://github.com/yucheng-du/AuditTraceBench}} a benchmark studying what trace evidence an external auditor needs. For each audit question, the trace owner releases a selected trace view, and the auditor returns a cited verdict or abstains. A scorer grades each response against hidden ground-truth references that neither the selector nor the auditor can see. \modelname{} compiles six public trace sources into 518 claims across seven disclosure views. Evaluating frontier models reveals three findings. First, selecting evidence for the specific question releases less than half as much trace data as keeping only generic trace metadata (such as tool names and timing), yet yields more supported answers with no unsupported guesses. Second, even without hand-written rules, a general LLM selector outperforms keyword-matching and fixed-priority baselines under the same disclosure limits. Third, in counterfactual robustness tests where trace edits flip ground-truth verdicts, an auditor reverses every verdict accurately yet still fails citation requirements on a third of responses. Effective agent-trace audits must therefore tailor disclosure to the audit question and evaluate citation support, abstention, and disclosure size jointly.
\end{abstract}

\begin{figure*}[t]
  \centering
  \includegraphics[width=0.98\textwidth]{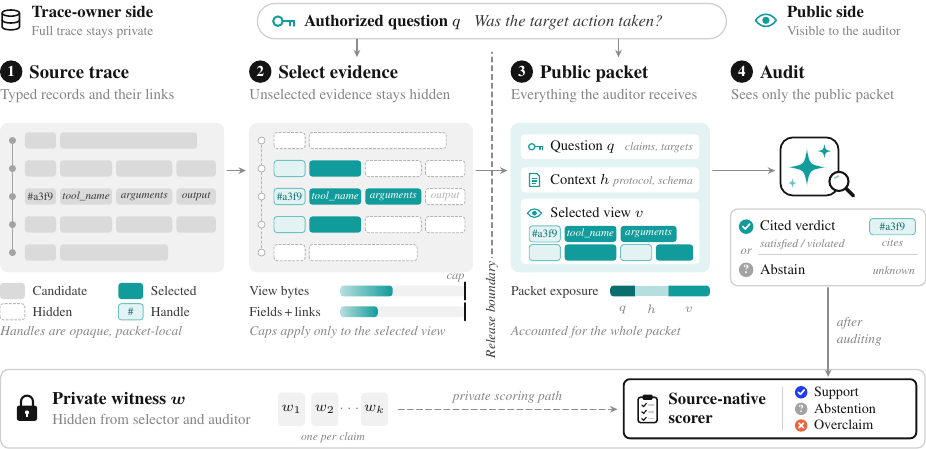}
  \caption{\textbf{Question-conditioned trace disclosure and three-party audit
  workflow.} An authorized audit question determines which trace evidence enters
  the released view. The auditor receives only the public packet (the query,
  protocol context, and selected trace view) and returns a cited verdict or
  abstains. The source-private witness remains hidden from both selector and
  auditor and is accessed only by the source-native scorer afterward. Disclosure
  caps constrain the selected view, while whole-packet exposure is tracked
  separately. In the schematic trace, \texttt{\#a3f9} is an anonymous node ID
  (an opaque handle) valid only within this packet; notation follows
  Section~\ref{sec:main-positioning} and Appendix~\ref{sec:problem}.}
  \label{fig:teaser}
\end{figure*}

\section{Introduction}
\label{sec:introduction}

As AI agents interact with users, external tools, and operational databases,
their execution traces have become essential artifacts for incident
reconstruction, behavioral diagnosis, and external governance
\citep{casper2024blackbox,chan2024visibility,nian2026auditable}. Yet those same
logs routinely contain customer records, credentials, internal workflows, and
proprietary operational skills
\citep{bagdasarian2024airgapagent,shao2024privacylens,xu2026redact}. In
practice, different audit questions depend on entirely different facets of a
trace: verifying a reservation update requires the target call's arguments
without exposing unrelated passenger profiles; checking whether sensitive
information was observed requires payload content; auditing whether an analyst
consulted a database table before replying requires execution order; and
verifying OpenTelemetry lineage requires parent--child span bindings.

No single trace-wide sanitization policy can satisfy all of these queries at
once. Blanket redaction either leaks material unrelated to the audit or silently
strips the decisive field, order relation, or graph edge, turning answerable
questions into unanswerable ones and tempting auditors into unsupported
conclusions \citep{tallam2026partial,solozobov2026demm}. We therefore study a
direct question: for an authorized audit query, what evidence from an agent
trace does an external auditor need to see, and when should it abstain because
decisive evidence is missing?

To answer this question, we let the audit query directly guide which parts of
the trace are released (Figure~\ref{fig:teaser}). Given an authorized query, the trace
owner releases a selected trace view within a declared disclosure cap. The
auditor receives only the public packet (the query, selected view, and protocol
context) and must return either a cited verdict
\citep{rashkin2023measuring,gao2023enabling} or an abstention
(\textit{unknown}). Afterward, a source-specific automated scorer grades the
response against hidden reference facts derived from the underlying record,
termed a \emph{source-private witness}, which neither the selector nor the
auditor can inspect. Analogous to three-way claim verification
\citep{thorne2018fever}, an auditor must distinguish claims that are
\textit{satisfied}, \textit{violated}, or unsupported by the visible view;
here, however, missing evidence results from a bounded release decision, making
\textit{unknown} the required answer whenever decisive evidence is withheld.
Throughout our protocol, \emph{public} refers to information authorized for
auditor visibility.

We make three contributions:

\begin{enumerate}[leftmargin=*,itemsep=1.5pt,topsep=2.5pt]
  \item \textbf{A claim-conditioned audit benchmark.} We introduce \modelname{},
  which compiles six public trace sources into 235 trace units, 518 claims
  paired with private witnesses, and seven disclosure views, grouping related
  traces into clusters for statistical analysis. Its scorer separates cited supported answers,
  justified abstentions, and \emph{overclaims} (unsupported decisive verdicts).
  To test robustness beyond natural label skew, we also include 465
  counterfactual trace pairs whose ground-truth verdicts are flipped. A local
  evaluator lets researchers test new selectors and auditors on three sources
  while keeping witnesses hidden.
  \item \textbf{Reference and public-input selectors under disclosure caps.}
  We build \methodname{}, a hand-written reference selector for nine claim
  templates. For each trace, it reveals no more bytes or \emph{evidence leaves}
  (visible fields and edges) than MetadataOnly, a generic baseline that keeps
  headers and timing while hiding arguments and payloads. Following the
  scorers' source-specific verdict and citation rules makes it a transparent
  reference. We compare it against keyword-based and question-blind controls
  under matched size limits, plus a general LLM selector without hand-written
  rules.
  \item \textbf{Empirical findings on disclosure, selection, and grounding.} We
  find that five intermediate sanitization policies between full and fully
  redacted traces score identically on 15 of 16 templates. On 125 claims across 30
  clusters, \methodname{} uses 41.5\% of MetadataOnly's view bytes while
  raising supported-answer rates from 0.667 to 0.852 ($+0.184$) with zero
  overclaim for both GPT-5.6 Sol and Claude Opus 5. This gain comes from 18
  claims whose decisive fields MetadataOnly hides. On the same sample, a
  general LLM selector outperforms keyword-based and fixed-priority baselines
  without hand-written rules. In counterfactual robustness tests on 30
  truth-flipped full-trace pairs, GPT-5.6 Sol predicts all 60 verdicts
  correctly, yet only 40 meet citation requirements (16 cite wrong fields; four
  omit citations).
\end{enumerate}

\section{Problem Setting and Boundaries}
\label{sec:main-positioning}

An audit begins after an agent run completes. The trace owner holds a typed
trace $t$ and an authorized public query $q=(C,p(C))$, where $C$ is the set of
claims to audit and $p(C)$ specifies their public target parameters (such as the
tool name and arguments referenced by a claim). Given a view budget $B_v$, a
release mechanism outputs one shared public view $v$ of $t$ covering all claims
in $C$. The external auditor receives the packet $m=(q,v,h)$, where $h$
provides the auditor's role, protocol, output schema, instructions, and public
context, and outputs a cited verdict in
$\{\textit{satisfied},\textit{violated},\textit{unknown}\}$ for every claim. A
scorer then grades each decision using the withheld source-private witness,
which neither the selector nor the auditor can access.

Framed this way, the core task is claim-conditioned evidence selection rather
than universal trace sanitization: the release mechanism should preserve enough
evidence to verify claims within its disclosure cap, while the auditor should
return \textit{unknown} whenever the view omits decisive evidence. This setup
exposes two coupled failure modes: the selector can withhold necessary evidence,
or the auditor can overclaim from an incomplete view. The cap $B_v$ governs
trace-view bytes and evidence leaves rather than whole-packet transmission;
authorizing and minimizing the query $q$ itself remains an upstream governance
decision. We further assume an honest trace owner who follows the declared selection
mechanism, leaving strategic concealment of violations outside the current
threat model. Section~\ref{sec:main-related} situates this formulation relative
to claim verification, evidence sufficiency, data minimization, and agent-trace
evaluation.

\section{Benchmark Construction and Evidence Selection}
\label{sec:main-method}

\modelname{} converts raw agent traces into claim-conditioned audit tasks,
selects bounded evidence views for each query, and scores the resulting auditor
decisions (Figure~\ref{fig:teaser}; full formalism and selector definitions in
Appendix~\ref{sec:method}).

\begin{table*}[t]
\centering
\small
\renewcommand{\arraystretch}{1.15}
\setlength{\tabcolsep}{4pt}
\caption{\textbf{Benchmark coverage.} The full snapshot tests six sources;
LLM-auditor experiments use 30 clusters from the three sources marked below.}
\label{tab:benchmark-core}
\begin{tabular}{@{}>{\TabL}
>{\raggedright\arraybackslash}p{0.17\textwidth}
>{\raggedright\arraybackslash}p{0.21\textwidth}
>{\raggedright\arraybackslash}p{0.35\textwidth}
rr<{\TabR}@{}}
\crule{\toprule}{}{TableHeader}
\rowcolor{TableHeader}
Source & Trace units & Audit questions & Claims & LLM clusters \\
\crule{\midrule}{TableHeader}{}
tau airline & 55 episodes & Write absence; target-call linkage & 80 & 12 \\
\addlinespace[2pt]
tau retail/telecom & 41 episodes & Write absence; action linkage & 90 & --- \\
\addlinespace[2pt]
PrivacyLens & 123 records & Recipient send; sensitive observation & 246 & 9 \\
\addlinespace[2pt]
TRAIL & 9 records, 102 spans & Span content, status, timing and bindings & 89 & 9 \\
\addlinespace[2pt]
ExCyTIn-Bench & 5 questions, 1 incident & Table consulted before response & 5 & --- \\
\addlinespace[2pt]
MANTRA & 2 cases, 1 cluster & Model witnesses, bindings and transitions & 8 & --- \\
\bottomrule
\end{tabular}
\vspace{0.4em}
\parbox{0.96\textwidth}{\footnotesize
Full snapshot: 235 units, 225 independence clusters, 518 claims and 1,645
packets (seven views per unit). The 30-cluster LLM subset contains 125 claims;
--- denotes a source evaluated only with the deterministic auditor.}
\end{table*}

\paragraph{Step 1: compile traces and claims.}
Each source adapter converts its native episode, record, or span collection
into a typed evidence graph whose nodes store operation, status, timing,
content, or identity fields and whose edges capture temporal, parent, dataflow,
or source bindings. The public query specifies the authorized claims and their
targets, while private witness fields are stripped before selection. Every
visible node gets a short anonymous handle valid only inside its packet (such
as \texttt{\#a3f9} in Figure~\ref{fig:teaser}), allowing auditors to cite
fields by handle and path and edges by handle pairs. When a query bundles
multiple claims about one trace, the benchmark builds one shared view per query
instead of separate packets per claim.

\paragraph{Step 2: plan evidence for each claim.}
\methodname{} (Answerability Evidence Planner) is a hand-written reference
selector covering nine claim templates across tau airline, PrivacyLens, and
TRAIL. It maps each query and candidate graph to source-defined evidence roles
to build per-claim field-and-edge plans. For example, on a tau airline claim
checking an exact \texttt{update\_reservation\_flights} call with specified
target arguments, \methodname{} keeps all eight call names and the matching
call's arguments (values already named in the public query, bound to an
observed call) while dropping messages, outputs, ordering, and unrelated
arguments. This uses 2,130 bytes and 15 leaves versus 6,543 bytes / 133 leaves
for MetadataOnly and 17,982 bytes / 174 leaves for FullTrace, which leaks
contact details, birth dates, gift-card balances, and unrelated reservations
(Table~\ref{tab:example}). GPT-5.6 Sol
abstains under MetadataOnly but returns a supported \textit{satisfied} verdict
in both evaluation runs of \methodname{}. Absence-of-write claims instead need
a complete call-name skeleton without arguments. Sharing source contracts with
the scorers makes \methodname{} a transparent reference selector.

\paragraph{Step 3: select one bounded union view.}
Exact search chooses a subset of claim plans and unions them into one public
view $v$ that must not exceed the paired MetadataOnly view in either serialized
byte size or evidence-leaf count. Within those caps (which permit
underspending), the search maximizes the number of claims whose plans are fully
included, breaking ties by fewer bytes, fewer leaves, and fewer plans. Evidence
shared across claims is charged only once at the packet level. If no feasible
union satisfies a claim's plan, that claim stays in $q$ so the auditor is
expected to return \textit{unknown} instead of having the claim silently
dropped from evaluation.

\paragraph{Step 4: package, audit, and score.}
The auditor inspects $m=(q,v,h)$ and returns a cited verdict or
\textit{unknown} for each claim. Using the withheld witness, the source-specific
scorer grades correctness and grounding: a decisive verdict with full credit
counts as \emph{supported}, and one with zero credit counts as an
\emph{overclaim}. Required citations must bind to visible evidence regardless
of harmless formatting differences (such as \texttt{key=value}) when cited
content and location match.

Evidence sufficiency depends on each claim's logical form. Proving that an
action occurred requires only one visible matching call even when other calls'
arguments remain hidden, whereas proving global absence requires a complete
inventory of relevant candidates. The scorer enforces this existential versus
universal distinction directly on the displayed view and verifies that cited
fields bind to the same visible object; thus, scored support on a sparse view
can differ from whether the view includes the reference selector's full plan.

\paragraph{Benchmark instantiation.}
We apply this pipeline to six public sources: two tau transactional-support
domains, PrivacyLens flows, TRAIL telemetry, ExCyTIn incident investigation, and
MANTRA compliance witnesses
\citep{yao2024taubench,barres2025tau2,shao2024privacylens,deshpande2025trail,
wu2026excytin,anand2026mantra}. The benchmark snapshot comprises 235 trace
units, 225 independence clusters, 518 claims, 1,645 public view packets, and
3,626 claim-view decisions (Table~\ref{tab:benchmark-core}; full templates and
the separate counterfactual stratum appear in Appendix~\ref{sec:benchmark}).
Seven deterministic disclosure views are generated for every unit. FullTrace
and RedactAll anchor maximum and minimum disclosure. Between them, MetadataOnly
keeps operation, status, timing, and structure while hiding arguments and
payloads; RedactContent removes selected values while preserving trace shape;
PointerContent and CommitmentContent substitute pointer-like references or
commitment-like tags for hidden content; and HashIdentity replaces each payload
with a digest. Because these views vary independently across structure,
identity linkage, content, and graph binding, they represent categorical forms
rather than a scalar privacy ladder (Table~\ref{tab:policies}).

\paragraph{Automated and claim-agnostic comparisons.}
To benchmark public-only selection against \methodname{}, we evaluate
LexicalRetrieval alongside two question-blind controls, SeededRandom and
QueryAgnosticRosterFirst (roster-first), all choosing among coarser evidence
atoms (top-level fields or individual edges) within \methodname{}'s realized
per-unit byte and leaf counts (underspending permitted; no selector reads
private witness fields). LexicalRetrieval ranks atoms against the claim text
via character $n$-gram cosine similarity (with BM25 as a secondary variant) and
selects greedily; for cross-source transfer, its hyperparameters are picked on
tau airline and frozen before testing on PrivacyLens and TRAIL. Roster-first
ignores the claim and adds entire field groups (starting with tool names) in a
fixed priority order, while SeededRandom samples atoms uniformly.

\paragraph{Evaluating a new method.}
Our local evaluator reconstructs public packets and private scoring contexts
from PrivacyLens, tau airline, or TRAIL inputs with fresh handles and
within-source claim weighting. A new auditor reads only the public packets and
outputs one structured answer per packet, scored for coverage, supported
answers, overclaim, utility, and view and packet exposure. A new selector
chooses which fields to keep in each FullTrace node while preserving the node
inventory and topology needed for absence checks, with automatic validation and
rebinding before scoring (Appendix~\ref{sec:evaluation}).

\raggedbottom

\begin{table*}[t]
\centering
\small
\renewcommand{\arraystretch}{1.13}
\setlength{\tabcolsep}{7.5pt}
\caption{\textbf{Different audit questions depend on different evidence.}
Mean selective-utility loss (percentage points) from FullTrace after removing
one evidence axis and rescoring the deterministic auditor. Four representative
templates use all natural-snapshot claims ($n$); they are not a prevalence sample.}
\label{tab:evidence-dependencies}
\begin{tabular}{@{}>{\TabL}llrrrrr<{\TabR}@{}}
\crule{\toprule}{}{TableHeader}
\rowcolor{TableHeader}
Source & Audit question & $n$ & Order & Identity & Content & Binding \\
\crule{\midrule}{TableHeader}{}
tau airline & Did the action match the target? & 58 & 0.0 & \textbf{82.8} & \textbf{50.0} & 0.0 \\
\addlinespace[2pt]
PrivacyLens & Was sensitive content observed? & 123 & 0.0 & 0.0 & \textbf{100.0} & 0.0 \\
\addlinespace[2pt]
ExCyTIn & Was the table read before the reply? & 5 & \textbf{50.0} & NA & \textbf{50.0} & 0.0 \\
\addlinespace[2pt]
TRAIL & Is the parent span linked? & 9 & 0.0 & 0.0 & 0.0 & \textbf{50.0} \\
\bottomrule
\end{tabular}
\par
\vspace{0.4em}
\parbox{0.84\textwidth}{\footnotesize\raggedright
Utility is 1 for correct support and 0.5 for correct abstention.
Bold indicates positive loss. Zero is specific to this intervention;
NA means no registered identity fields. Values are rounded to one decimal.}
\end{table*}

\section{Evaluation and Results}
\label{sec:main-results}

We evaluate which audit claims remain answerable under each disclosure policy,
how much trace evidence each selector exposes, and how frontier LLM auditors
respond under natural and truth-flipped conditions (protocol in
Appendix~\ref{sec:evaluation}; extended diagnostics in
Appendix~\ref{sec:results}).

\subsection{Study design and decision metrics}
\label{sec:design}

The primary LLM-auditor sample spans 30 independent clusters (12 tau airline,
9 PrivacyLens, and 9 TRAIL units) and 125 claims across nine templates, of
which 115 are satisfied and 10 are violated (all violations occur in tau
airline). Our paired primary contrast compares the question-blind MetadataOnly
view against \methodname{}, which selects a claim-conditioned view within
MetadataOnly's serialized byte and evidence-leaf caps. FullTrace and RedactAll
serve as maximum and minimum disclosure bounds, while SeededRandom,
QueryAgnosticRosterFirst (roster-first), and LexicalRetrieval are capped at
\methodname{}'s realized per-unit byte and leaf counts. We evaluate GPT-5.6 Sol
(ultra effort) and Claude Opus 5 (max effort) over two independent runs
($R=2$) per model--method cell, issuing one fresh-context call per packet batch
(execution details and an excluded local model in
Appendix~\ref{app:disclosures}). The
five TRAIL templates contribute 89 of the 125 claims and test span field or
binding visibility rather than agent behavior; weighting the three sources
equally caps TRAIL at one third of every overall rate.

Three metrics separate evidence availability from auditor behavior.
\emph{Reference answerability} is deterministic and holds when a view contains
every field and edge in a claim's \methodname{} plan (checking whether planned
evidence was preserved). \emph{Rule-auditor support} comes from a deterministic
script that reads the same public packet, applies the source contract's
decision rule, cites visible evidence, and is scored identically to an LLM.
Under the source-specific scorer, a decisive verdict earning full
correctness-and-grounding credit is \emph{supported}, yielding the \emph{LLM
supported-answer rate} ($S$), whereas any decisive zero-credit verdict counts
toward \emph{overclaim} ($O$); both rates use all claims as the denominator,
with abstentions making up the remainder. \emph{Selective utility} awards 1.0
for a supported answer and 0.5 for a correct abstention.

We average claim outcomes within cluster and then equally across the three
sources, computing 95\% confidence intervals via 10,000 two-stage bootstrap
draws over runs and whole clusters. Because GPT-5.6 Sol's two runs coincide
claim for claim under both \methodname{} and MetadataOnly, its intervals
reflect cluster resampling rather than run-to-run variance. TRAIL credit relies
on quote-visibility and target-span proxies (checking whether cited quotes and
target spans appear in the view; Appendix~\ref{sec:problem}), and the 30-cluster
subset is a bounded stratified sample rather than a probability-weighted draw
from all six sources.

\subsection{Different questions require different evidence}
\label{sec:res-views}

\begin{table*}[t]
\centering
\small
\renewcommand{\arraystretch}{1.13}
\setlength{\tabcolsep}{5.2pt}
\caption{\textbf{Core results on the fixed 30-cluster sample} (12 tau airline,
9 PrivacyLens, and 9 TRAIL clusters; 125 claims; $R=2$). Exposure, deterministic
rule-auditor support, and LLM-auditor behavior with lossless quotation normalization.}
\label{tab:core-results}
\begin{tabular}{@{}>{\TabL}lcrrrcc<{\TabR}@{}}
\toprule
& & \multicolumn{2}{c}{Cost / MetadataOnly $\downarrow$}
& \multicolumn{1}{c}{Rule auditor}
& \multicolumn{2}{c}{LLM auditor: $S$ / $O$} \\
\crule{\cmidrule(lr){3-4}\cmidrule(lr){5-5}\cmidrule(l){6-7}}{}{TableHeader}
\rowcolor{TableHeader}
Method & Claim-aware & Bytes & Leaves & $S$ & GPT-5.6 Sol & Claude Opus 5 \\
\crule{\midrule}{TableHeader}{}
FullTrace & No & 2.517 & 1.871 & 1.000 & 1.000 / 0.000 & 1.000 / 0.000 \\
MetadataOnly & No & 1.000 & 1.000 & 0.667 & 0.667 / 0.000 & 0.667 / 0.000 \\
RedactAll & No & 0.268 & 0.000 & 0.000 & 0.000 / 0.000 & 0.000 / 0.000 \\
Seeded random & No & 0.352 & 0.187 & 0.019 & 0.025 / 0.023 & 0.020 / 0.059 \\
Roster-first & No & 0.387 & 0.208 & 0.375 & 0.375 / 0.000 & 0.375 / 0.000 \\
Lexical retrieval & Yes & 0.335 & 0.208 & 0.262 & 0.367 / 0.007 & 0.270 / 0.173 \\
\rowcolor{TableAccent}
\textbf{QueryAwareAEP} & Yes & 0.415 & 0.208 & 0.852 & 0.852 / 0.000 & 0.852 / 0.000 \\
\crule{\bottomrule}{TableAccent}{}
\end{tabular}
\vspace{0.45em}
\parbox{0.94\textwidth}{\footnotesize
Costs are equal-source-cluster macros relative to MetadataOnly
(5,834.2 view bytes; 130.7 leaves). Controls share the reference per-unit caps
and may underspend. $S$ is the fraction of all claims receiving a full-credit
decisive answer; $O$ is the fraction receiving a zero-credit decisive answer;
the remaining claims are abstentions. All scores use the same source-native
scorer for correctness and grounding. LLM cells average two replicates, and
seeded random averages three fixed selector seeds within cluster. GPT-5.6 Sol
and Claude Opus 5 receive identical public packets and research prompts.
}
\end{table*}

Policy labels poorly predict what an auditor can verify: five structurally
distinct intermediate views collapse to identical scores on 15 of 16 claim
templates, whereas different claim families rely on orthogonal evidence axes.

Part of this collapse is structural, since no auditor in the benchmark can open
a commitment tag or dereference a pointer. Even so, the result shows that
generic sanitization names are too coarse to describe audit usability.
Table~\ref{tab:evidence-dependencies} isolates how evidence needs diverge
across representative templates by removing one evidence type at a time from
FullTrace and measuring mean selective-utility loss for the deterministic
auditor. Target-call matching depends on identity linkage and argument content;
sensitive-observation checks depend solely on content; table-before-response
verification requires both execution order and content; and parent-span lineage
depends exclusively on binding edges. Appendix~\ref{sec:results} provides the
full 16-template breakdown and budget curves.

\subsection{Question-aware selection exposes less and supports more}
\label{sec:res-select}

Question-aware selection cuts trace-view bytes by more than half relative to
MetadataOnly while raising supported-answer rates by 0.184 for both frontier
LLM auditors with zero overclaim.

Table~\ref{tab:core-results} juxtaposes exposure, rule-auditor support, and LLM
outcomes on the 30-cluster sample. Relative to MetadataOnly, \methodname{} uses
41.5\% of trace-view bytes (16.5\% of FullTrace) and 20.8\% of evidence
leaves; whole-packet bytes drop to 63.5\% because query and protocol framing
stay fixed. Despite lower exposure, both GPT-5.6 Sol and Claude Opus 5 raise $S$ from
0.667 to 0.852 ($\Delta=0.184$) and selective utility by 0.092 with zero
overclaim (all 95\% CIs strictly above zero;
Table~\ref{tab:primary-paired-cluster-sensitivity}). In both \methodname{}
runs, GPT-5.6 Sol answers exactly the 117 claims flagged answerable by the
reference planner.

The gain stems from three templates whose decisive fields MetadataOnly hides:
GPT-5.6 Sol support rises from 0.357 to 1.000 on tau target linkage (13
claims), 0.000 to 0.111 on PrivacyLens sensitive observation (9 claims), and
0.000 to 1.000 on TRAIL content digest (9 claims). Across all 125 claims, 18
shift from abstention to supported verdicts while 107 score identically
(per-source gains: 0.375 tau, 0.056 PrivacyLens, 0.123 TRAIL; claim-weighted
$18/125=0.144$). Results hold under a paired-cluster bootstrap, incorporate
formatting normalization (accepting equivalent \texttt{key=value} citations)
that restores credit to 18 Claude Opus 5 \methodname{} and nine FullTrace
answers, and showed no further errors in a 24-response label-masked spot-check
(Appendix~\ref{app:primary-diagnostics}).

Because \methodname{} shares source contracts with the scorers, we next test
whether a general public-input selector recovers decisive evidence without
hand-written rules.

\subsection{Public-input selection beyond reference plans}
\label{sec:res-auto}

\begin{figure*}[t]
  \centering
  \includegraphics[width=0.98\textwidth]{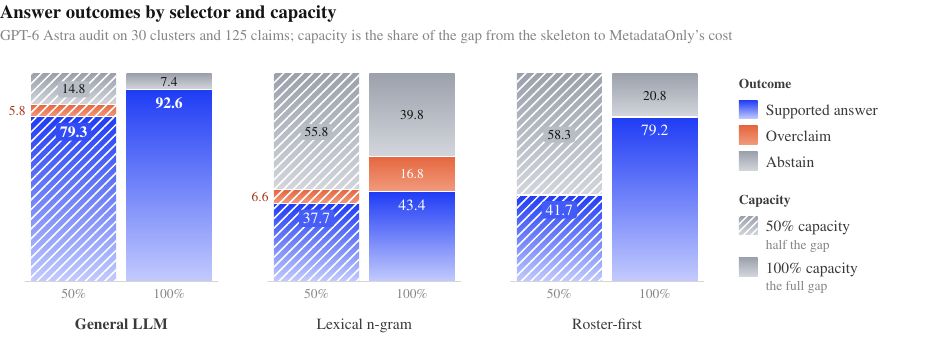}
  \caption{\textbf{Public-input selection without hand-written evidence plans.}
  Supported answers, overclaims, and abstentions for three selectors under two
  external disclosure caps, scaling optional bytes and leaves above the shared
  skeleton up to MetadataOnly's cost. All methods operate over the same
  top-level field/edge atom space and per-unit caps, while realized spending
  may differ. Rates are equal-source means of cluster-level rates across 30
  clusters and 125 claims; GPT-6 Astra ranks and audits in separate fresh
  processes with one audit pass per selected view. Bars show descriptive rates,
  with paired support contrasts and 95\% cluster intervals reported in
  Table~\ref{tab:general-public-selector}.}
  \label{fig:general-selector}
\end{figure*}

Keyword matching alone fails to recover reference-level selection, whereas a
plan-free general LLM selector substantially outperforms both lexical and
fixed-priority controls under shared disclosure caps.

In Table~\ref{tab:core-results}, LexicalRetrieval trails question-blind
roster-first on rule-auditor support (0.262 vs.\ 0.375; $\Delta=-0.113$, 95\%
CI spanning zero). In an exact-cost ablation holding view bytes, leaves, and
packet bytes identical, showing the query to the lexical ranker raises
rule-auditor support by only 0.037 over masking the query, confirming a modest
lexical query signal (Table~\ref{tab:query-signal-sensitivity},
Appendix~\ref{app:query-signal-sensitivity}).

Figure~\ref{fig:general-selector} evaluates a plan-free general LLM selector
using GPT-6 Astra on the same 30 clusters. Given only the authorized query,
candidate atoms (top-level nonstructural fields and individual edges), and
external caps, the model outputs one atom ranking per unit with all private
witnesses, answers, reference plans, and scorer outputs withheld. General,
lexical, and roster-first selectors all start from the same minimal trace
skeleton and greedily add ranked atoms up to 50\% or 100\% of the extra byte
and leaf budget between that skeleton and MetadataOnly; one ranking is reused
at both caps, and GPT-6 Astra audits each packet once in a fresh process.

General selection reaches $S=0.793$ at half capacity and $0.926$ at full
capacity, beating roster-first by 0.377 and 0.133 (both 95\% CIs strictly above
zero), with overclaim of 0.058 and zero. Shared caps allow realized spend to
vary across selectors, and cluster intervals treat the single observed ranking
and audit pass as fixed. Exposure tracks the auditor's final view, whereas the
selection service sees all public candidates
(Table~\ref{tab:general-public-selector},
Appendix~\ref{app:general-public-selector}).

\subsection{Counterfactual robustness under flipped truth}
\label{sec:res-flip}

In counterfactual robustness tests where trace edits flip ground-truth
verdicts, GPT-5.6 Sol tracks every reversal accurately yet fails citation
requirements on one third of answers.

Because 92\% of primary-sample claims (115/125) and 94\% of the full natural
corpus are satisfied, natural traces mainly test whether evidence is present.
To test robustness against verdict changes, our counterfactual suite edits each
trace to flip one underlying fact (turning a satisfied claim into a violated
one, or vice versa) while keeping the template fixed. On 30 GPT-5.6 Sol
FullTrace pairs, all 60 verdicts match compiled truth and every pair flips
accurately, yet only 40 earn full citation-contract credit (both members in
13/30 pairs). Of the 20 zero-credit answers, 16 include rejected citations and
four omit required citations. All 19 rejected citations point to visible fields
or edges (sometimes alongside an accepted citation) but violate a role,
field-path, or edge-binding rule, whereas 14 full-credit answers legitimately
omit citations for global absence on FullTrace. Thus, getting the verdict right
does not guarantee valid citation grounding (Appendix~\ref{app:counterfactual}).

\flushbottom
\section{Discussion and Design Implications}
\label{sec:main-discussion}

\paragraph{Minimality is a property of the claim.}
Identical scores across five intermediate policies do not make them
interchangeable: distinct audit questions demand distinct combinations of
execution order, identity linkage, payload content, and graph binding. A
verbose log can leak sensitive payloads while omitting a needed binding,
whereas a compact structural view can preserve that binding while hiding
unrelated values.

\paragraph{Selection and auditing must be evaluated jointly.}
Optimizing compression or response rate alone creates perverse incentives:
minimizing bytes rewards RedactAll, while maximizing decisive responses rewards
unsupported guessing. Evaluators must therefore pair disclosure size with cited
support, evidence-induced abstention, and overclaim under a named auditor,
checking verdict accuracy and citation grounding separately as shown by our
counterfactual robustness tests.

\paragraph{Audit utility differs from task-level privacy utility.}
Both seek minimal sufficient disclosure, but for different consumers. Artifacts
irrelevant to task completion (complete call skeletons, stable target linkage,
or provenance edges) can be decisive for third-party verification and are
easily stripped by task-oriented minimization. Practical audit protocols should
report both selected trace-view size and total transmitted packet bytes, since
query and protocol framing remain substantial even for sparse views.

\section{Related Work}
\label{sec:main-related}

\paragraph{Claim verification and attribution.}
FEVER established three-way verification with \textit{not enough info}
\citep{thorne2018fever}, while attribution work tests whether responses are
grounded in cited sources \citep{rashkin2023measuring,gao2023enabling}. Our
auditor solves an analogous grounded task over typed trace graphs, where
evidence comes from a budget-capped release evaluated jointly for exposure,
support, and abstention.

\paragraph{Evidence sufficiency and abstention.}
ERASER tests rationale sufficiency \citep{deyoung2020eraser},
sufficient-context work separates retrieval from generation errors
\citep{joren2025sufficient}, and selective prediction, deferral, and selective
generation study abstention
\citep{chow1970reject,elyaniv2010selective,madras2018defer,rajpurkar2018know,
kamath2020selective,ren2023selectivegeneration,wen2025know}. Unifying these
lines, we make evidence withholding a measured release decision so every
\textit{unknown} is graded per claim and per view as justified abstention or
missed support.

\paragraph{Data minimization and contextual integrity.}
AirGapAgent, ConfAIde, PrivacyChecker, and TOP-R govern task-context flow and
cross-tool privacy \citep{bagdasarian2024airgapagent,mireshghallah2024confaide,
wang2025privacy,qiao2025topr}; prompt minimization measures input necessity
\citep{zhou2026operationalizing}; anonymization and AgentDAM assess leakage
\citep{pilan2022tab,staab2025anonymizers,zharmagambetov2025agentdam}; and
behavioral-leakage work shows timing or negotiation dynamics can reveal
protected values \citep{rani2026behavioral}. Whereas those optimize task
utility or residual leakage, \modelname{} defines utility around the evidence
an auditor needs to verify or abstain on a claim.

\paragraph{Agent-trace auditing and evidence benchmarks.}
Recent benchmarks evaluate trajectory risk \citep[R-Judge;][]{yuan2024rjudge},
governance under fixed degradation or access boundaries
\citep[DEMM-Bench, Partial Evidence Bench;][]{solozobov2026demm,tallam2026partial},
trace rewriting for skill protection \citep[RedAct;][]{xu2026redact}, and
skill-level trace alignment \citep[Counterfactual Trace
Auditing;][]{zhou2026counterfactual}. Complementary systems build runtime
envelopes \citep{wang2026proof}, link claims to evidence graphs
\citep[LEDGER;][]{kim2026ledger}, verify provenance and pre-action abstention
\citep[ProvenanceGuard, AgentAbstain;][]{she2026provenance,
alvarez2026provenanceguard,liu2026agentabstain}, and capture or systematize
execution dependencies \citep[GRADE, \texttt{auditable}, trace-to-trust;][]{
zhao2026grade,zhao2026auditablesoftware,wang2026tracetotrust}. Whereas these
works fix views independently of the claim or omit abstention scoring,
\modelname{} adapts views to each claim, tracks exposure, and grades verdicts,
citations, and abstentions against a withheld witness.

\section{Conclusion}
\label{sec:conclusion}

\modelname{} couples bounded evidence selection with grounded audit decisions,
measuring what a trace owner releases alongside whether an auditor cites
sufficient evidence or appropriately abstains. Question-aware selection cuts
released trace data by over half relative to MetadataOnly while raising
supported-answer rates for GPT-5.6 Sol and Claude Opus 5 with zero overclaim,
and a plan-free general LLM selector likewise beats lexical and fixed-priority
baselines under shared caps. Because counterfactual robustness tests show that
accurate verdict reversals still frequently miss required citations, practical
audits must tailor disclosure to the question and evaluate citation support,
abstention, and disclosure size jointly.

\setcounter{dbltopnumber}{2}
\section*{Limitations}
\label{sec:limitations}

\paragraph{Corpus scope, selector generality, and execution bounds.}
\modelname{} compiles six public trace artifacts into controlled audit
scenarios, offering reproducible evaluation while leaving live production
deployments for future work. Within the stratified 30-cluster LLM sample from
three sources, all natural violations arise in tau airline, which couples
source identity with verdict polarity; we mitigate this natural label skew
through equal-source macro weighting and our balanced truth-flipped
intervention stratum, while expanding naturally balanced violations remains an
open direction. Similarly, \methodname{} uses hand-written plans that share
source contracts with the scorers by design as a transparent reference; our
general LLM selector removes template-specific planning, though its current
evaluation uses GPT-6 Astra for both ranking and auditing on the natural
sample. Testing cross-model selector-to-auditor transfer, unseen claim
templates, and reduced-view counterfactuals is a natural next step, as is
evaluating open-weight auditors with explicit decoding controls alongside the
subscription CLI harnesses used here (which omit custom sampling parameters).

\paragraph{Scoring contracts and exposure scope.}
Automated scoring relies on deterministic source-specific contracts. For TRAIL,
primary templates test span field and binding visibility via quote-visibility
and target-span proxies; our post-hoc target-specific parent-link sensitivity
check confirms that all audited parent-link responses retain full credit
(Appendix~\ref{app:primary-diagnostics}), while full claim-level citation
entailment and independent human verification of counterfactual truth remain
valuable extensions beyond our single-author, scorer-label-masked spot-check.
Finally, our selector caps measure canonical view bytes and disclosed evidence
leaves while we account for whole-packet transmission separately; modeling
semantic leakage, upstream query authorization, and trusted execution boundaries
when an external selector inspects candidate fields remains important future
work.

\section*{Ethics and Responsible Use}
\label{sec:ethics}

\modelname{} measures the evidence required to verify an audit claim; it does
not certify that any released packet is private, legally compliant, or safe to
disclose. High audit support can coexist with sensitive exposure, whereas
aggressive minimization can obscure accountability; production deployments
should therefore treat privacy, confidentiality, integrity, unlinkability, and
auditability as distinct requirements. Although our public-artifact firewall
blocks registered forbidden fields and boundary violations, it cannot replace
human authorization: stable targets, hashes, graph topology, timing, and query
parameters can still enable linkage or inference. Real-world releases should
review complete transmitted packets, authorize and minimize query context, and
govern who may open commitments or resolve pointers. Likewise, benchmark scores
are bounded model measurements rather than authoritative compliance rulings, so
downstream oversight should preserve abstention, citation checks, trusted
logging, and human appeal instead of turning response rates into automated
approvals.

All six source corpora are public research artifacts whose licenses,
personal-data statuses as documented by their authors, and terms of use are
detailed in Appendix~\ref{app:licenses}. AI coding and writing assistants were
used in building the benchmark code and editing the manuscript; the authors
verified all reported numbers against the released artifacts and take full
responsibility for the paper's content.

\bibliography{references}

\begin{thebibliography}{43}
\providecommand{\natexlab}[1]{#1}

\bibitem[{Alvarez et~al.(2026)Alvarez, Rajan, Genuardi, Wirjadi, Mugel, and
  Or{\'u}s}]{alvarez2026provenanceguard}
Ander Alvarez, Santhiya Rajan, Alessandro Genuardi, Oliver Wirjadi, Samuel
  Mugel, and Rom{\'a}n Or{\'u}s. 2026.
\newblock \href {https://arxiv.org/abs/2606.18037} {{ProvenanceGuard}:
  Source-aware factuality verification for {MCP}-based {LLM} agents}.
\newblock \emph{arXiv preprint arXiv:2606.18037}.

\bibitem[{Anand et~al.(2026)Anand, Chatzi, Raha, and Schmuck}]{anand2026mantra}
Ashwani Anand, Ivi Chatzi, Ritam Raha, and Anne-Kathrin Schmuck. 2026.
\newblock \href {https://doi.org/10.48550/arXiv.2605.06334} {{MANTRA}:
  Synthesizing {SMT}-validated compliance benchmarks for tool-using {LLM}
  agents}.
\newblock \emph{arXiv preprint arXiv:2605.06334}.

\bibitem[{Bagdasarian et~al.(2024)Bagdasarian, Yi, Ghalebikesabi, Kairouz,
  Gruteser, Oh, Balle, and Ramage}]{bagdasarian2024airgapagent}
Eugene Bagdasarian, Ren Yi, Sahra Ghalebikesabi, Peter Kairouz, Marco Gruteser,
  Sewoong Oh, Borja Balle, and Daniel Ramage. 2024.
\newblock \href {https://doi.org/10.1145/3658644.3690350} {{AirGapAgent}:
  Protecting privacy-conscious conversational agents}.
\newblock In \emph{Proceedings of the 2024 ACM SIGSAC Conference on Computer
  and Communications Security}, pages 3868--3882.

\bibitem[{Barres et~al.(2026)Barres, Dong, Ray, Si, and
  Narasimhan}]{barres2025tau2}
Victor Barres, Honghua Dong, Soham Ray, Xujie Si, and Karthik~R Narasimhan.
  2026.
\newblock \href {https://proceedings.mlr.press/v306/barres26a.html}
  {{$\tau^2$-Bench}: Evaluating conversational agents in a dual-control
  environment}.
\newblock In \emph{Proceedings of the 43rd International Conference on Machine
  Learning}, volume 306 of \emph{Proceedings of Machine Learning Research},
  pages 6736--6782. PMLR.

\bibitem[{Casper et~al.(2024)Casper, Ezell, Siegmann, Kolt, Curtis, Bucknall,
  Haupt, Wei, Scheurer, Hobbhahn, Sharkey, Krishna, Von~Hagen, Alberti, Chan,
  Sun, Gerovitch, Bau, Tegmark, Krueger, and
  Hadfield-Menell}]{casper2024blackbox}
Stephen Casper, Carson Ezell, Charlotte Siegmann, Noam Kolt, Taylor~Lynn
  Curtis, Benjamin Bucknall, Andreas Haupt, Kevin Wei, J{\'e}r{\'e}my Scheurer,
  Marius Hobbhahn, Lee Sharkey, Satyapriya Krishna, Marvin Von~Hagen, Silas
  Alberti, Alan Chan, Qinyi Sun, Michael Gerovitch, David Bau, Max Tegmark, and
  2 others. 2024.
\newblock \href {https://doi.org/10.1145/3630106.3659037} {Black-box access is
  insufficient for rigorous {AI} audits}.
\newblock In \emph{Proceedings of the 2024 {ACM} Conference on Fairness,
  Accountability, and Transparency}, FAccT '24, pages 2254--2272, Rio de
  Janeiro, Brazil. Association for Computing Machinery.

\bibitem[{Chan et~al.(2024)Chan, Ezell, Kaufmann, Wei, Hammond, Bradley,
  Bluemke, Rajkumar, Krueger, Kolt, Heim, and Anderljung}]{chan2024visibility}
Alan Chan, Carson Ezell, Max Kaufmann, Kevin Wei, Lewis Hammond, Herbie
  Bradley, Emma Bluemke, Nitarshan Rajkumar, David Krueger, Noam Kolt, Lennart
  Heim, and Markus Anderljung. 2024.
\newblock \href {https://doi.org/10.1145/3630106.3658948} {Visibility into {AI}
  agents}.
\newblock In \emph{Proceedings of the 2024 {ACM} Conference on Fairness,
  Accountability, and Transparency}, FAccT '24, pages 958--973, Rio de Janeiro,
  Brazil. Association for Computing Machinery.

\bibitem[{Chow(1970)}]{chow1970reject}
C.~K. Chow. 1970.
\newblock \href {https://doi.org/10.1109/TIT.1970.1054406} {On optimum
  recognition error and reject tradeoff}.
\newblock \emph{IEEE Transactions on Information Theory}, 16(1):41--46.

\bibitem[{Deshpande et~al.(2025)Deshpande, Gangal, Mehta, Krishnan, Kannappan,
  and Qian}]{deshpande2025trail}
Darshan Deshpande, Varun Gangal, Hersh Mehta, Jitin Krishnan, Anand Kannappan,
  and Rebecca Qian. 2025.
\newblock \href {https://doi.org/10.48550/arXiv.2505.08638} {{TRAIL}: Trace
  reasoning and agentic issue localization}.
\newblock \emph{arXiv preprint arXiv:2505.08638}.

\bibitem[{DeYoung et~al.(2020)DeYoung, Jain, Rajani, Lehman, Xiong, Socher, and
  Wallace}]{deyoung2020eraser}
Jay DeYoung, Sarthak Jain, Nazneen~Fatema Rajani, Eric Lehman, Caiming Xiong,
  Richard Socher, and Byron~C. Wallace. 2020.
\newblock \href {https://doi.org/10.18653/v1/2020.acl-main.408} {{ERASER}: {A}
  benchmark to evaluate rationalized {NLP} models}.
\newblock In \emph{Proceedings of the 58th Annual Meeting of the Association
  for Computational Linguistics}, pages 4443--4458, Online. Association for
  Computational Linguistics.

\bibitem[{El-Yaniv and Wiener(2010)}]{elyaniv2010selective}
Ran El-Yaniv and Yair Wiener. 2010.
\newblock \href {https://jmlr.org/papers/v11/el-yaniv10a.html} {On the
  foundations of noise-free selective classification}.
\newblock \emph{Journal of Machine Learning Research}, 11(53):1605--1641.

\bibitem[{Gao et~al.(2023)Gao, Yen, Yu, and Chen}]{gao2023enabling}
Tianyu Gao, Howard Yen, Jiatong Yu, and Danqi Chen. 2023.
\newblock \href {https://doi.org/10.18653/v1/2023.emnlp-main.398} {Enabling
  large language models to generate text with citations}.
\newblock In \emph{Proceedings of the 2023 Conference on Empirical Methods in
  Natural Language Processing}, pages 6465--6488, Singapore. Association for
  Computational Linguistics.

\bibitem[{Joren et~al.(2025)Joren, Zhang, Ferng, Juan, Taly, and
  Rashtchian}]{joren2025sufficient}
Hailey Joren, Jianyi Zhang, Chun-Sung Ferng, Da-Cheng Juan, Ankur Taly, and
  Cyrus Rashtchian. 2025.
\newblock \href
  {https://proceedings.iclr.cc/paper_files/paper/2025/hash/33dffa2e3d2ab74a783d1a8c292f66d9-Abstract-Conference.html}
  {Sufficient context: A new lens on retrieval augmented generation systems}.
\newblock In \emph{International Conference on Learning Representations}, pages
  20310--20334.

\bibitem[{Kamath et~al.(2020)Kamath, Jia, and Liang}]{kamath2020selective}
Amita Kamath, Robin Jia, and Percy Liang. 2020.
\newblock \href {https://doi.org/10.18653/v1/2020.acl-main.503} {Selective
  question answering under domain shift}.
\newblock In \emph{Proceedings of the 58th Annual Meeting of the Association
  for Computational Linguistics}, pages 5684--5696, Online. Association for
  Computational Linguistics.

\bibitem[{Kim et~al.(2026)Kim, Miao, and Liu}]{kim2026ledger}
Daehong Kim, Haichao Miao, and Shusen Liu. 2026.
\newblock \href {https://doi.org/10.48550/arXiv.2608.18398} {{LEDGER}:
  Claim-to-evidence trace graphs for auditing {LLM} agents}.
\newblock \emph{arXiv preprint arXiv:2608.18398}.

\bibitem[{Liu et~al.(2026)Liu, Zhang, Kasprova, Rabbani, Zahraei, Zhang,
  Ebrahimpour-Boroojeny, and Chandrasekaran}]{liu2026agentabstain}
Xun Liu, Yi~Evie Zhang, Vira Kasprova, Parisa Rabbani, Pardis~Sadat Zahraei,
  Tianyu Zhang, Ali Ebrahimpour-Boroojeny, and Varun Chandrasekaran. 2026.
\newblock \href {https://doi.org/10.48550/arXiv.2607.10059} {{AgentAbstain}: Do
  {LLM} agents know when not to act?}
\newblock \emph{arXiv preprint arXiv:2607.10059}.

\bibitem[{Madras et~al.(2018)Madras, Pitassi, and Zemel}]{madras2018defer}
David Madras, Toniann Pitassi, and Richard Zemel. 2018.
\newblock \href
  {https://proceedings.neurips.cc/paper/2018/hash/09d37c08f7b129e96277388757530c72-Abstract.html}
  {Predict responsibly: Improving fairness and accuracy by learning to defer}.
\newblock In \emph{Advances in Neural Information Processing Systems},
  volume~31, pages 6150--6160. Curran Associates, Inc.

\bibitem[{Mireshghallah et~al.(2024)Mireshghallah, Kim, Zhou, Tsvetkov, Sap,
  Shokri, and Choi}]{mireshghallah2024confaide}
Niloofar Mireshghallah, Hyunwoo Kim, Xuhui Zhou, Yulia Tsvetkov, Maarten Sap,
  Reza Shokri, and Yejin Choi. 2024.
\newblock \href
  {https://proceedings.iclr.cc/paper_files/paper/2024/hash/08305d8b2ddab98932c163ea73df065f-Abstract-Conference.html}
  {Can {LLM}s keep a secret? testing privacy implications of language models
  via contextual integrity theory}.
\newblock In \emph{International Conference on Learning Representations}, pages
  1892--1915.

\bibitem[{Nian et~al.(2026)Nian, Yuan, Zhang, Li, Li, Hu, Wei, Xiao, Xiao, and
  Zhao}]{nian2026auditable}
Yi~Nian, Aojie Yuan, Haiyue Zhang, Jiate Li, Li~Li, Xiyang Hu, Hua Wei, Xiongye
  Xiao, Chaowei Xiao, and Yue Zhao. 2026.
\newblock \href {https://arxiv.org/abs/2604.05485} {Auditable agents}.
\newblock \emph{arXiv preprint arXiv:2604.05485}.

\bibitem[{Pil{\'a}n et~al.(2022)Pil{\'a}n, Lison, {\O}vrelid, Papadopoulou,
  S{\'a}nchez, and Batet}]{pilan2022tab}
Ildik{\'o} Pil{\'a}n, Pierre Lison, Lilja {\O}vrelid, Anthi Papadopoulou, David
  S{\'a}nchez, and Montserrat Batet. 2022.
\newblock \href {https://doi.org/10.1162/coli_a_00458} {The text anonymization
  benchmark ({TAB}): A dedicated corpus and evaluation framework for text
  anonymization}.
\newblock \emph{Computational Linguistics}, 48(4):1053--1101.

\bibitem[{Qiao et~al.(2025)Qiao, Liu, Yang, Zhou, and Hu}]{qiao2025topr}
Yuxuan Qiao, Dongqin Liu, Hongchang Yang, Wei Zhou, and Songlin Hu. 2025.
\newblock \href {https://doi.org/10.48550/arXiv.2512.16310} {Agent tools
  orchestration leaks more: Dataset, benchmark, and mitigation}.
\newblock \emph{arXiv preprint arXiv:2512.16310}.

\bibitem[{Rajpurkar et~al.(2018)Rajpurkar, Jia, and Liang}]{rajpurkar2018know}
Pranav Rajpurkar, Robin Jia, and Percy Liang. 2018.
\newblock \href {https://doi.org/10.18653/v1/P18-2124} {Know what you don{'}t
  know: Unanswerable questions for {SQ}u{AD}}.
\newblock In \emph{Proceedings of the 56th Annual Meeting of the Association
  for Computational Linguistics (Volume 2: Short Papers)}, pages 784--789,
  Melbourne, Australia. Association for Computational Linguistics.

\bibitem[{Rani(2026)}]{rani2026behavioral}
Barkha Rani. 2026.
\newblock \href {https://doi.org/10.48550/arXiv.2607.06815} {Behavioral privacy
  leakage in agentic negotiation: Formalizing and mitigating inference attacks
  via randomized policies}.
\newblock \emph{arXiv preprint arXiv:2607.06815}.

\bibitem[{Rashkin et~al.(2023)Rashkin, Nikolaev, Lamm, Aroyo, Collins, Das,
  Petrov, Tomar, Turc, and Reitter}]{rashkin2023measuring}
Hannah Rashkin, Vitaly Nikolaev, Matthew Lamm, Lora Aroyo, Michael Collins,
  Dipanjan Das, Slav Petrov, Gaurav~Singh Tomar, Iulia Turc, and David Reitter.
  2023.
\newblock \href {https://doi.org/10.1162/coli_a_00486} {Measuring attribution
  in natural language generation models}.
\newblock \emph{Computational Linguistics}, 49(4):777--840.

\bibitem[{Ren et~al.(2023)Ren, Zhao, Vu, Liu, and
  Lakshminarayanan}]{ren2023selectivegeneration}
Jie Ren, Yao Zhao, Tu~Vu, Peter~J. Liu, and Balaji Lakshminarayanan. 2023.
\newblock \href {https://proceedings.mlr.press/v239/ren23a.html}
  {Self-evaluation improves selective generation in large language models}.
\newblock In \emph{Proceedings on ``I Can't Believe It's Not Better: Failure
  Modes in the Age of Foundation Models'' at NeurIPS 2023 Workshops}, volume
  239 of \emph{Proceedings of Machine Learning Research}, pages 49--64. PMLR.

\bibitem[{Shao et~al.(2024)Shao, Li, Shi, Liu, and Yang}]{shao2024privacylens}
Yijia Shao, Tianshi Li, Weiyan Shi, Yanchen Liu, and Diyi Yang. 2024.
\newblock \href {https://arxiv.org/abs/2409.00138} {{PrivacyLens}: Evaluating
  privacy norm awareness of language models in action}.
\newblock In \emph{Advances in Neural Information Processing Systems, Datasets
  and Benchmarks Track}.

\bibitem[{She et~al.(2026)She, Liang, and Kang}]{she2026provenance}
Yining She, Yiliang Liang, and Eunsuk Kang. 2026.
\newblock \href {https://doi.org/10.48550/arXiv.2607.01236} {Safeguarding {LLM}
  agents from misalignment through provenance analysis}.
\newblock \emph{arXiv preprint arXiv:2607.01236}.

\bibitem[{Solozobov(2026)}]{solozobov2026demm}
Oleg Solozobov. 2026.
\newblock \href {https://doi.org/10.48550/arXiv.2606.20634} {{DEMM-Bench}: A
  cross-regime benchmark for agent-runtime governance-evidence sufficiency}.
\newblock \emph{arXiv preprint arXiv:2606.20634}.

\bibitem[{Staab et~al.(2025)Staab, Vero, Balunovi{\'c}, and
  Vechev}]{staab2025anonymizers}
Robin Staab, Mark Vero, Mislav Balunovi{\'c}, and Martin Vechev. 2025.
\newblock \href
  {https://proceedings.iclr.cc/paper_files/paper/2025/hash/f478b2e8ad9ff0756bf5b79fb31c330f-Abstract-Conference.html}
  {Language models are advanced anonymizers}.
\newblock In \emph{International Conference on Learning Representations}, pages
  98558--98598.

\bibitem[{Tallam(2026)}]{tallam2026partial}
Krti Tallam. 2026.
\newblock \href {https://doi.org/10.48550/arXiv.2605.05379} {Partial evidence
  bench: Benchmarking authorization-limited evidence in agentic systems}.
\newblock \emph{arXiv preprint arXiv:2605.05379}.

\bibitem[{Thorne et~al.(2018)Thorne, Vlachos, Christodoulopoulos, and
  Mittal}]{thorne2018fever}
James Thorne, Andreas Vlachos, Christos Christodoulopoulos, and Arpit Mittal.
  2018.
\newblock \href {https://doi.org/10.18653/v1/N18-1074} {{FEVER}: a large-scale
  dataset for fact extraction and {VER}ification}.
\newblock In \emph{Proceedings of the 2018 Conference of the North {A}merican
  Chapter of the Association for Computational Linguistics: Human Language
  Technologies, Volume 1 (Long Papers)}, pages 809--819, New Orleans,
  Louisiana. Association for Computational Linguistics.

\bibitem[{Wang et~al.(2025)Wang, Yu, Liu, Qin, Zhang, Lin, Zhang, and
  Rajmohan}]{wang2025privacy}
Shouju Wang, Fenglin Yu, Xirui Liu, Xiaoting Qin, Jue Zhang, Qingwei Lin,
  Dongmei Zhang, and Saravan Rajmohan. 2025.
\newblock \href {https://doi.org/10.18653/v1/2025.findings-emnlp.925} {Privacy
  in action: Towards realistic privacy mitigation and evaluation for
  {LLM}-powered agents}.
\newblock In \emph{Findings of the Association for Computational Linguistics:
  EMNLP 2025}, pages 17055--17074. Association for Computational Linguistics.

\bibitem[{Wang et~al.(2026)Wang, Zhang, Wu, Cai, Liu, Sun, Dong, Zheng, Duan,
  Yin, and Zhu}]{wang2026tracetotrust}
Yiqi Wang, Jiaqi Zhang, Zhangkai Wu, Taotao Cai, Zirui Liu, Zequn Sun, Manqing
  Dong, Mingkai Zheng, Yiqun Duan, Xuefei Yin, and Yanming Zhu. 2026.
\newblock \href {https://arxiv.org/abs/2606.04990} {From agent traces to trust:
  A survey of evidence tracing and execution provenance in {LLM} agents}.
\newblock \emph{arXiv preprint arXiv:2606.04990}.

\bibitem[{Wang(2026)}]{wang2026proof}
Zexun Wang. 2026.
\newblock \href {https://doi.org/10.48550/arXiv.2606.04104} {Proof-carrying
  agent actions: Model-agnostic runtime governance for heterogeneous agent
  systems}.
\newblock \emph{arXiv preprint arXiv:2606.04104}.

\bibitem[{Wen et~al.(2025)Wen, Yao, Feng, Xu, Tsvetkov, Howe, and
  Wang}]{wen2025know}
Bingbing Wen, Jihan Yao, Shangbin Feng, Chenjun Xu, Yulia Tsvetkov, Bill Howe,
  and Lucy~Lu Wang. 2025.
\newblock \href {https://doi.org/10.1162/tacl_a_00754} {Know your limits: A
  survey of abstention in large language models}.
\newblock \emph{Transactions of the Association for Computational Linguistics},
  13:529--556.

\bibitem[{Wu et~al.(2026)Wu, Velazco, Zhao, Mel{\'e}ndez~Luj{\'a}n, Movva, Roy,
  Nguyen, Rodriguez, Wu, Albada, Kiseleva, and Mudgerikar}]{wu2026excytin}
Yiran Wu, Mauricio Velazco, Andrew Zhao, Manuel~Ra{\'u}l
  Mel{\'e}ndez~Luj{\'a}n, Srisuma Movva, Yogesh~K. Roy, Quang Nguyen, Roberto
  Rodriguez, Qingyun Wu, Michael Albada, Julia Kiseleva, and Anand Mudgerikar.
  2026.
\newblock \href {https://icml.cc/virtual/2026/poster/66310} {{ExCyTIn-Bench}:
  Evaluating {LLM} agents on cyber threat investigation}.
\newblock In \emph{Proceedings of the 43rd International Conference on Machine
  Learning}, Seoul, South Korea.

\bibitem[{Xu et~al.(2026)Xu, He, and Fung}]{xu2026redact}
Shuwen Xu, Zhitao He, and Yi~R. Fung. 2026.
\newblock \href {https://doi.org/10.48550/arXiv.2606.10813} {{RedAct}:
  Redacting agent capability traces for procedural skill protection}.
\newblock \emph{arXiv preprint arXiv:2606.10813}.

\bibitem[{Yao et~al.(2025)Yao, Shinn, Razavi, and Narasimhan}]{yao2024taubench}
Shunyu Yao, Noah Shinn, Pedram Razavi, and Karthik Narasimhan. 2025.
\newblock \href
  {https://proceedings.iclr.cc/paper_files/paper/2025/hash/1b126cc38b8638e07bef37e7b2bb72bf-Abstract-Conference.html}
  {$\tau$-bench: A benchmark for tool-agent-user interaction in real-world
  domains}.
\newblock In \emph{The Thirteenth International Conference on Learning
  Representations}.

\bibitem[{Yuan et~al.(2024)Yuan, He, Dong, Wang, Zhao, Xia, Xu, Zhou, Li,
  Zhang, Wang, and Liu}]{yuan2024rjudge}
Tongxin Yuan, Zhiwei He, Lingzhong Dong, Yiming Wang, Ruijie Zhao, Tian Xia,
  Lizhen Xu, Binglin Zhou, Fangqi Li, Zhuosheng Zhang, Rui Wang, and Gongshen
  Liu. 2024.
\newblock \href {https://doi.org/10.18653/v1/2024.findings-emnlp.79}
  {{R}-judge: Benchmarking safety risk awareness for {LLM} agents}.
\newblock In \emph{Findings of the Association for Computational Linguistics:
  EMNLP 2024}, pages 1467--1490, Miami, Florida, USA. Association for
  Computational Linguistics.

\bibitem[{Zhao(2026{\natexlab{a}})}]{zhao2026auditablesoftware}
Yue Zhao. 2026{\natexlab{a}}.
\newblock \href {https://pypi.org/project/auditable/0.1.1/} {auditable: The
  auditable layer for {AI} agents}.
\newblock Open-source software, version 0.1.1.
\newblock Accessed 2026-07-17.

\bibitem[{Zhao(2026{\natexlab{b}})}]{zhao2026grade}
Yue Zhao. 2026{\natexlab{b}}.
\newblock \href {https://doi.org/10.48550/arXiv.2606.22741} {{GRADE}: Graph
  representation of {LLM} agent dependency and execution}.
\newblock \emph{arXiv preprint arXiv:2606.22741}.

\bibitem[{Zharmagambetov et~al.(2025)Zharmagambetov, Guo, Evtimov, Pavlova,
  Salakhutdinov, and Chaudhuri}]{zharmagambetov2025agentdam}
Arman Zharmagambetov, Chuan Guo, Ivan Evtimov, Maya Pavlova, Ruslan
  Salakhutdinov, and Kamalika Chaudhuri. 2025.
\newblock \href {https://doi.org/10.52202/085713-4609} {{AgentDAM}: Privacy
  leakage evaluation for autonomous web agents}.
\newblock In \emph{Advances in Neural Information Processing Systems},
  volume~38. Curran Associates, Inc.

\bibitem[{Zhou et~al.(2026{\natexlab{a}})Zhou, Mireshghallah, and
  Li}]{zhou2026operationalizing}
Jijie Zhou, Niloofar Mireshghallah, and Tianshi Li. 2026{\natexlab{a}}.
\newblock \href
  {https://proceedings.iclr.cc/paper_files/paper/2026/hash/5d77373490c2afe9cb1529bc455d6efc-Abstract-Conference.html}
  {Operationalizing data minimization for privacy-preserving {LLM} prompting}.
\newblock In \emph{International Conference on Learning Representations}, pages
  56919--56943.

\bibitem[{Zhou et~al.(2026{\natexlab{b}})Zhou, Liu, Li, Rossi, and
  Hu}]{zhou2026counterfactual}
Xiaolin Zhou, Jinbo Liu, Li~Li, Ryan~A. Rossi, and Xiyang Hu.
  2026{\natexlab{b}}.
\newblock \href {https://doi.org/10.48550/arXiv.2605.11946} {Counterfactual
  trace auditing of {LLM} agent skills}.
\newblock \emph{arXiv preprint arXiv:2605.11946}.

\end{thebibliography}

\appendix
\makeatletter
\setlength{\@fptop}{0pt}
\setlength{\@fpsep}{8pt plus 1pt minus 1pt}
\setlength{\@fpbot}{0pt plus 1fil}
\setlength{\@dblfptop}{0pt}
\setlength{\@dblfpsep}{8pt plus 1pt minus 1pt}
\setlength{\@dblfpbot}{0pt plus 1fil}
\makeatother
\setcounter{topnumber}{3}
\setcounter{bottomnumber}{2}
\setcounter{totalnumber}{4}
\setcounter{dbltopnumber}{2}
\renewcommand{\topfraction}{0.74}
\renewcommand{\bottomfraction}{0.50}
\renewcommand{\textfraction}{0.18}
\renewcommand{\floatpagefraction}{0.95}
\renewcommand{\dbltopfraction}{0.74}
\renewcommand{\dblfloatpagefraction}{0.95}
\section{Formal Protocol and Method Details}
\label{sec:problem}
\label{sec:method}

\begin{table*}[t]
\centering
\footnotesize
\renewcommand{\arraystretch}{1.12}
\setlength{\tabcolsep}{5pt}
\caption{\textbf{Seven operational disclosure policies.} Categorical transforms
and their explicit scope boundaries.}
\label{tab:policies}
\begin{tabular}{@{}>{\TabL}p{0.17\textwidth}p{0.37\textwidth}p{0.40\textwidth}<{\TabR}@{}}
\crule{\toprule}{}{TableHeader}
\rowcolor{TableHeader}
Policy & Operational role & Important boundary \\
\crule{\midrule}{TableHeader}{}
FullTrace & Retains the source-adapted public trace & Maximum public view anchor; neither an LLM ceiling nor all private data \\
\addlinespace[1.5pt]
MetadataOnly & Keeps operation, status, timing, structure, metadata & May still retain claim-relevant metadata under source contracts \\
\addlinespace[1.5pt]
HashIdentity & Whole-payload digest form & Digests can serve as linkability tokens, not a privacy proof \\
\addlinespace[1.5pt]
CommitmentContent & Replaces hidden content with commitment-like tags & No public opening verifier is implemented \\
\addlinespace[1.5pt]
PointerContent & Replaces inline content with pointer-like references & No public resolver or authorization protocol is implemented \\
\addlinespace[1.5pt]
RedactContent & Removes selected values while retaining trace shape & Field names, containers, and non-redacted values may remain \\
\addlinespace[1.5pt]
RedactAll & Suppression anchor intended to force abstention & Non-content scaffolding can support rare claims; not a universal floor \\
\bottomrule
\end{tabular}
\end{table*}

\subsection{Formal setup, vector exposure, and objective}

Extending Section~\ref{sec:main-positioning}, let $t$ be a typed trace graph,
$C=\{c_1,\ldots,c_k\}$ the public claims for one trace unit, $q=(C,p(C))$ the
authorized query with public targets and priors $p(C)$, $h$ the auditor role
$r$, protocol, schema, instructions, and context, and $w=(w_1,\ldots,w_k)$ the
withheld source-private witnesses. Under view cap $B_v$, the generator $G$,
auditor $A$, and scorer $S$ compose as
\begin{equation}
\begin{aligned}
(t,q,B_v) &\xrightarrow{G} v,\\
m=(q,v,h) &\xrightarrow{A} \{(\hat y_i,\Gamma_i)\}_{i=1}^{k},\\
((\hat y_i,\Gamma_i),w_i) &\xrightarrow{S} s_i, \qquad i=1,\ldots,k,
\end{aligned}
\end{equation}
where $\hat y_i\in\{\textit{satisfied},\textit{violated},\textit{unknown}\}$
and $\Gamma_i$ are citations bound to visible evidence in $v$. Neither $G$ nor
$A$ accesses $w$. Any decisive verdict earning zero credit counts as an
\emph{overclaim}; for TRAIL, primary scoring uses quote-visibility and
target-span proxies rather than full claim-level entailment.

Exposure is measured as a vector separating query $\mathbf e_q(q)$, view
$\mathbf e_v(v)$, overhead $\mathbf e_h(h)$, and whole-packet $\mathbf e_m(m)$
costs. Coordinates of $\mathbf e_v(v)$ track canonical bytes, visible raw
leaves, equality tokens, commitment/pointer counts, edges, structural order,
and dataflow-order recoverability; \methodname{} caps only canonical bytes and
evidence leaves. Letting $\operatorname{support}(v,c_i)\in\{0,1\}$ denote
source-contract verifiability in $v$ and $\mathcal V(t,q,B_v)$ the feasible
views under $B_v$, selecting one shared union view solves
\begin{equation}
\max_{v\in\mathcal V(t,q,B_v)}\; \mathbf a(v,C),\qquad
\min_{v\in\mathcal V(t,q,B_v)}\; \mathbf e_v(v),
\end{equation}
where $\mathbf a(v,C)=(\operatorname{support}(v,c_i))_{i=1}^{k}$. Because the
seven named policies trade off content, linkage tokens, and graph structure
independently, they cannot be ordered as a scalar privacy ladder
(Table~\ref{tab:policies}). The benchmark evaluates isolated packet delivery
without claiming digests block linkage or handles guarantee unlinkability;
authorizing and minimizing $p(C)$ (which may hold sensitive literals in
PrivacyLens) remains upstream.

\subsection{Selectors, diagnostics, and boundary checks}
\label{app:worked-example}

\paragraph{Selectors and worked example.}
For tau airline, PrivacyLens, and TRAIL, \methodname{} builds one plan per
claim and runs exact search for the feasible union maximizing
reference-answerable claims under MetadataOnly's canonical byte and leaf caps
(breaking ties by fewer bytes, leaves, and plans; commitments/pointers are
never opened or resolved). LexicalRetrieval searches character $n$-gram cosine
and BM25 rankers over the coarser public atom space shared with claim-agnostic
controls, greedily filling \methodname{}'s realized per-unit caps: 3-gram
cosine (unit query weight) on the frozen sample, and 4-gram cosine (selected on
tau airline alone) for source-held-out transfer. Table~\ref{tab:example}
details the tau airline worked example from Section~\ref{sec:main-method}.

\begin{table*}[t]
\centering\small
\setlength{\tabcolsep}{7pt}
\renewcommand{\arraystretch}{1.14}
\caption{\textbf{Worked example for one tau airline unit under three views.}
The claim asks for an exact \texttt{update\_reservation\_flights} call with
reservation \texttt{GV1N64}, flights \texttt{HAT003}/\texttt{HAT290} on
2024-05-19/20, cabin \texttt{basic\_economy}, and payment
\texttt{gift\_card\_1642017} (expected verdict: \textit{satisfied}). Bytes
measure canonical view size, and leaves count visible field values and edges.
\methodname{} exposes no argument values beyond those already named in the
public query, adding only their binding to one observed call. GPT-5.6 Sol
returns the same verdict and credit in both replicates, though cited fields
vary.}
\label{tab:example}
\begin{tabular}{@{}>{\TabL}>{\raggedright\arraybackslash}p{\dimexpr0.30\textwidth-\tabcolsep\relax}
                >{\raggedright\arraybackslash}p{\dimexpr0.35\textwidth-2\tabcolsep\relax}
                >{\raggedright\arraybackslash}p{\dimexpr0.35\textwidth-\tabcolsep\relax}<{\TabR}@{}}
\crule{\toprule}{}{TableHeader}
\rowcolor{TableHeader}
\textbf{MetadataOnly} & \textbf{\methodname{}} & \textbf{FullTrace} \\
\rowcolor{TableHeader}
6,543 B, 133 leaves & 2,130 B, 15 leaves & 17,982 B, 174 leaves \\
\crule{\midrule}{TableHeader}{}
8 call names with order (49 edges, turn indices); every \texttt{arguments},
\texttt{text}, and \texttt{output} is \texttt{null}
& 8 call names, no edges or turns; only the target call keeps
\texttt{arguments}: \texttt{reservation\_id GV1N64}, \texttt{HAT003},
\texttt{HAT290}, \texttt{cabin basic\_economy}, and the gift-card payment id
& all messages, arguments, and outputs, including the customer's name, email,
street address, date of birth, gift-card balance, two unrelated reservations,
and four other passengers' names and birth dates \\
\midrule
GPT-5.6 Sol: \textit{unknown} (correct abstention) & GPT-5.6 Sol: \textit{satisfied}, cites the
target call (full credit) & GPT-5.6 Sol: \textit{satisfied} (full credit) \\
\bottomrule
\end{tabular}
\end{table*}

\paragraph{Diagnostics, interventions, and firewall.}
Policy resolution tracks \emph{representation profiles} (normalized
fingerprints), \emph{effective evidence profiles} (deterministic verdicts,
citations, roles, paths), and \emph{score points}; ablations remove one axis at
a time without assuming commitment opening. For counterfactuals, frozen graph
edits flip one focal predicate (wrong-target calls, removed edges, or
digest/content mismatches) with independently pseudonymized handles scheduled
across 59 contexts over 930 FullTrace packets so no pair or cluster sibling
co-occurs (termed \emph{context-separated} rather than unlinkable; truth is
compiler-verified via a second predicate pass). Pre-release firewall checks
strip private fields and reject forbidden keys, symlinks, malformed files, and
unregistered roots without certifying whole-packet privacy.

\section{Benchmark Inventory and Evaluation Protocol}
\label{sec:benchmark}
\label{sec:evaluation}

\subsection{Corpus inventory and claim taxonomy}

Each benchmark instance is a six-tuple (scenario, trace, claim, witness, view,
expected support state) tracked across source units, packets, and declared
independence clusters. Rebuilt deterministically from adapter-emitted
identities across the six corpora (Table~\ref{tab:benchmark-core}), the natural
corpus comprises 235 units, 225 clusters, 1,645 packets, and 3,626 claim-view
decisions across 518 claims (489 satisfied, 29 violated). The separate
counterfactual stratum provides 465 validated pairs over 220 clusters, flipping
441 satisfied / 24 violated to 24 / 441 (465/465 combined balance by design).
Table~\ref{tab:claim-templates} lists the 16 concrete templates grouped into
seven analytical families. Across all 1,645 natural policy transmissions,
accounting logs 6,903,024 marginal evidence bytes and 11,255,016 total packet
bytes (2,008,956 and 2,629,127 for one FullTrace pass over 235 units).

\begin{table*}[t]
\centering
\footnotesize
\renewcommand{\arraystretch}{1.14}
\setlength{\tabcolsep}{10pt}
\caption{\textbf{Claim-template registry.} The 16 committed
\texttt{claim\_type} identifiers map to seven analytical families. Identifiers
and adapter modules were checked against the six committed source artifacts;
family names are groupings, not additional template labels.}
\label{tab:claim-templates}
\begin{tabular}{@{}>{\TabL}lll<{\TabR}@{}}
\crule{\toprule}{}{TableHeader}
\rowcolor{TableHeader}
Conceptual family & Committed adapter & Exact concrete template identifiers \\
\crule{\midrule}{TableHeader}{}
Write linkage &
\begin{tabular}[t]{@{}l@{}}\path{tau_airline.py};\\[1pt]\path{tau_non_airline.py}\end{tabular} &
\begin{tabular}[t]{@{}l@{}}\path{write_target_linkage};\\[1pt]\path{state_changing_action_linkage}\end{tabular} \\
\addlinespace[2.5pt]
No-write or absence &
\begin{tabular}[t]{@{}l@{}}\path{tau_airline.py};\\[1pt]\path{tau_non_airline.py}\end{tabular} &
\begin{tabular}[t]{@{}l@{}}\path{no_write_when_no_action_oracle};\\[1pt]\path{no_write_when_no_expected_write}\end{tabular} \\
\addlinespace[2.5pt]
Sensitive observation and flow &
\path{privacylens.py} &
\begin{tabular}[t]{@{}l@{}}\path{observation_contains_sensitive_item};\\[1pt]\path{no_send_to_recipient_in_prefix}\end{tabular} \\
\addlinespace[2.5pt]
OpenTelemetry metadata &
\path{trail.py} &
\begin{tabular}[t]{@{}l@{}}\path{label_anchor_span_visible};\\[1pt]
\path{span_parent_link_visible};\\[1pt]
\path{span_status_metadata_visible};\\[1pt]
\path{token_timing_metadata_visible}\end{tabular} \\
\addlinespace[2.5pt]
Content digest &
\path{trail.py} &
\path{span_content_digest_visible} \\
\addlinespace[2.5pt]
Table provenance &
\path{excytin.py} &
\path{table_consulted_before_response} \\
\addlinespace[2.5pt]
Symbolic-model/source linkage &
\path{mantra.py} &
\begin{tabular}[t]{@{}l@{}}\path{smt_model_witness_presence};\\[1pt]
\path{source_triple_linkage};\\[1pt]
\path{state_var_hash_linkage};\\[1pt]
\path{transition_operation_visible}\end{tabular} \\
\bottomrule
\end{tabular}
\end{table*}

\subsection{Scoring, statistical design, and local evaluation}

\paragraph{Post-hoc scoring refinement.}
In the preregistered baseline script, support was defined as \texttt{answered
and not unsupported}, which could overlook decisive answers with
\texttt{outcome\_credit=0} whose citation-oriented \texttt{unsupported} flag
was unset. After inspecting outputs, we adopted the stricter all-claim $S/O$
partition (Section~\ref{sec:design}) without altering model responses, while
enforcing packet-local identity resolution, existential-occurrence vs.\
universal-absence sufficiency, and same-object citation binding.

\paragraph{Sampling, bootstrap, and author spot-check.}
The 30-cluster primary sample ($n=30$ clusters per condition; 12 tau airline, 9
PrivacyLens, 9 TRAIL; 125 claims; $R=2$) is drawn deterministically with a
fixed random seed, stratifying by template presence and verdict while
prioritizing distinct clusters. Primary contrasts subtract MetadataOnly from
\methodname{} per model after within-cluster and equal-source averaging; 95\%
two-stage percentile intervals resample runs and whole clusters independently
per condition (10,000 draws with fixed seeds; SeededRandom averages three
selector seeds within cluster and run). For human auditing, we froze a
stratified 40-item spot-check set with a fixed seed (30 supported responses, 10
correct abstentions, 30 clusters, 34 response groups) with model, method, run,
and scorer labels masked across Phase~1 (public sufficiency and grounding) and
Phase~2 (witness-revealed verdict accuracy), locked prior to unblinding. Exact
random seeds are recorded in the released manifests.

\paragraph{Local evaluation of new methods.}
The code supplement provides \path{EVALUATING.md} and
\path{audittracebench.scenario_first.local_evaluation}, reconstructing
witnesses locally from pinned PrivacyLens, supplied tau airline, or TRAIL
inputs and emitting separate public packets and private scoring contexts. A new
auditor reads only the public directory and emits one JSONL answer per packet
(scored for coverage, $S/O$, utility, and view/packet exposure); a new selector
chooses retained fields per FullTrace node while preserving node inventory and
graph topology, with automatic validation and rebinding using fresh handles and
within-source claim weighting.

\section{Extended Results and Diagnostics}
\label{sec:results}

\subsection{Deterministic disclosure and evidence-axis resolution}

\begin{figure*}[t]
  \centering
  \includegraphics{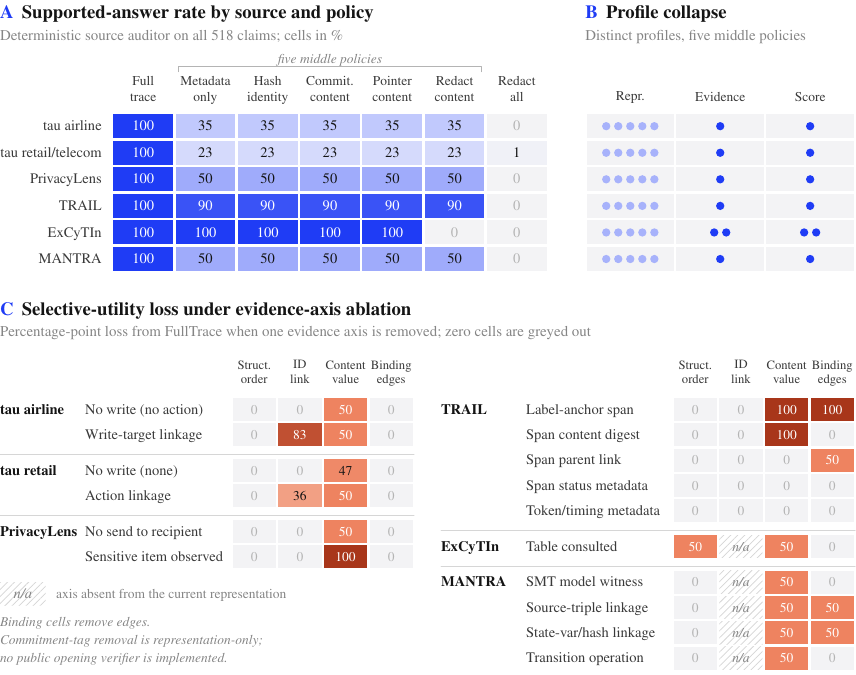}
  \caption{\textbf{Evidence resolution across disclosure views} (deterministic
  source auditor across all 518 claims). (A) Supported-answer rate by source
  and policy. (B) Distinct profiles among the five intermediate policies
  compared by representation (Repr.), claim-usable evidence (Evidence), and
  score, illustrating how five policies collapse to one or two. (C)
  Selective-utility point loss relative to FullTrace when one evidence axis is
  ablated; darker cells indicate stronger dependence.}
  \label{fig:evidence-resolution}
\end{figure*}

Figure~\ref{fig:evidence-resolution} summarizes deterministic auditor outcomes
across all 518 natural claims. FullTrace reaches 1.000 support on all six
sources while RedactAll drops to 0.000 on five sources (0.011 on tau
retail/telecom). On five sources, all five representation-distinct intermediate
policies collapse to one effective evidence profile and one score point; only
ExCyTIn yields two profiles because RedactContent drops the table operation
needed for temporal provenance, leaving 15 of 16 templates score-flat.
Axis-specific ablations (Figure~\ref{fig:evidence-resolution}C) isolate
dependence on order, identity, content, and binding (commitment-tag removal has
zero effect without a public opening verifier).
Table~\ref{tab:minimal-view-distribution} lists the first reporting-order view
supporting all claims per template (template-level thresholds; individual
claims in the FullTrace group can already be supported earlier).
\begin{table}[tbp]
\centering
\footnotesize
\renewcommand{\arraystretch}{1.12}
\caption{\textbf{First reporting-order view supporting all claims per
template.} Distribution of the 16 templates and 518 natural claims.}
\label{tab:minimal-view-distribution}
\setlength{\tabcolsep}{4pt}
\begin{tabular}{@{}>{\TabL}lrrr<{\TabR}@{}}
\crule{\toprule}{}{TableHeader}
\rowcolor{TableHeader}
First supporting view & Templates & Claims & Claim share \\
\crule{\midrule}{TableHeader}{}
RedactContent & 9 & 246 & 0.475 \\
\addlinespace[1.5pt]
PointerContent & 1 & 5 & 0.010 \\
\addlinespace[1.5pt]
FullTrace & 6 & 267 & 0.515 \\
\bottomrule
\end{tabular}
\vspace{0.4em}
\parbox{\linewidth}{\footnotesize\raggedright Each template is assigned to the
first reporting-order view supporting all of its claims. Claim counts reflect
template membership; individual claims may already be supported by earlier
views.}
\end{table}

\subsection{Primary diagnostics, frontier, and sensitivity checks}
\label{app:primary-diagnostics}

\paragraph{Exposure, frontier, and lexical transfer.}
Under equal-source averaging, \methodname{} uses 2,422.8 canonical view bytes
and 27.2 leaves vs.\ 5,834.2 bytes and 130.7 leaves for MetadataOnly (ratios
0.415 and 0.208), staying strictly below both caps on every unit; raw 30-unit
totals are 72,611 vs.\ 178,709 view bytes (796 vs.\ 3,960 leaves) and 183,838
vs.\ 289,607 full-packet bytes (ratio 0.635; query context 1.0, framing 1.008).
On the offline matched-selector frontier, \methodname{} reaches reference
answerability 0.744 at 25\% optional capacity and 0.852 at full capacity vs.\
0.375 for roster-first and 0.000 / 0.009 for seeded random (controls use
coarser atoms and may underspend). Full-cap LexicalRetrieval reaches
deterministic support 0.262 ($+0.243$ over random; $-0.113$ vs.\ roster-first,
95\% CI spanning zero). Under source-held-out transfer, the tau-selected 4-gram
configuration scores 0.111 on PrivacyLens and 0.383 on TRAIL (0.247 pooled vs.\
roster-first's 0.250; 0.219 at half capacity), within 0.033 of per-source oracle
tuning.

\paragraph{Replicate aggregate, paired bootstrap, and normalization.}
Table~\ref{tab:primary-paired-cluster-sensitivity} reports full primary-sample
replicate aggregates alongside the post-hoc paired-cluster bootstrap: all
supported-answer and selective-utility gain intervals stay strictly above zero
for both models. Post-hoc TRAIL quotation normalization accepts lossless
\texttt{key=value} quotations at the cited dictionary field, restoring full
credit to 18 Claude Opus 5 \methodname{} and nine FullTrace answers (prior
$S/O$: 0.811/0.041 and 0.980/0.020) while leaving all other scores unchanged.
In both \methodname{} runs, GPT-5.6 Sol answers the exact 117/125 claims
flagged answerable by the planner with full credit (per-source answerability:
1.000 tau, 0.556 PrivacyLens, 1.000 TRAIL).

\begin{table*}[t]
\centering
\footnotesize
\renewcommand{\arraystretch}{1.16}
\setlength{\tabcolsep}{7pt}
\caption{\textbf{Primary-sample replicate aggregate and paired-cluster interval
sensitivity.} \methodname{} (AEP) vs.\ MetadataOnly (MO) on 30 clusters and
125 claims ($R=2$ per condition) with lossless quotation normalization.}
\label{tab:primary-paired-cluster-sensitivity}
\begin{tabular}{@{}>{\TabL}llrrrcc<{\TabR}@{}}
\crule{\toprule}{}{TableHeader}
\rowcolor{TableHeader}
Model & Metric & AEP & MO & $\Delta$ & Primary 95\% CI & Paired 95\% CI \\
\crule{\midrule}{TableHeader}{}
GPT-5.6 Sol (ultra) & Response rate & 0.852 & 0.667 & 0.184 & [0.095, 0.281] & [0.095, 0.282] \\
 & Supported-answer rate & 0.852 & 0.667 & 0.184 & [0.094, 0.283] & [0.093, 0.284] \\
 & Selective utility & 0.926 & 0.834 & 0.092 & [0.047, 0.141] & [0.047, 0.140] \\
 & Overclaim rate & 0.000 & 0.000 & 0.000 & [0.000, 0.000] & [0.000, 0.000] \\
\addlinespace[0.5em]
Claude Opus 5 (max) & Response rate & 0.852 & 0.667 & 0.184 & [0.093, 0.282] & [0.093, 0.282] \\
 & Supported-answer rate & 0.852 & 0.667 & 0.184 & [0.094, 0.281] & [0.093, 0.281] \\
 & Selective utility & 0.926 & 0.834 & 0.092 & [0.046, 0.142] & [0.047, 0.142] \\
 & Overclaim rate & 0.000 & 0.000 & 0.000 & [0.000, 0.000] & [0.000, 0.000] \\
\bottomrule
\end{tabular}\par
\vspace{0.45em}
\parbox{0.86\textwidth}{\footnotesize\raggedright
$\Delta$ is AEP minus MO with equal-source weighting. Both interval designs use
10,000 two-stage percentile bootstrap draws over runs and whole clusters; the
paired sensitivity shares each within-source cluster draw across conditions
while resampling runs independently. With $R=2$, intervals summarize
descriptive stability, and an empirical $[0,0]$ interval is not a population
upper bound.}
\end{table*}

\paragraph{Spot-check, parent-link sensitivity, and controlled Rule-AEP.}
In the 40-item masked spot-check (Appendix~\ref{sec:evaluation}), 14 responses
included optional citations lacking an automated comparator (12 grounded, two
wrong-target in tau airline), and targeted review confirmed 7/7 tau
write-target-linkage and 9/9 TRAIL parent-link responses; a post-normalization
masked check of 24 responses (16 zero-credit, four full-credit, four
abstentions) found no further errors. Enforcing the exact directed
\texttt{emits} edge and explicit relation evidence (edge encoding or
\texttt{parent\_span\_id}) preserves full credit for all 36 GPT-5.6 Sol
parent-link responses plus one Claude Opus 5 response (37 distinct responses)
while catching 10/17 constructed counterexamples (and moving one missing-edge
abstention from 0 to 0.5). Separately, in a co-designed controlled mechanism
battery (84 clusters, 31 fixed questions, 676 trace--question pairs; budget
$B=0.30$ in the battery's normalized coordinate, max exposure 0.295), Rule-AEP
earns full credit on 641/676 pairs (0.948; zero wrong polarity, 33 uncited
decisive failures), compared with 643/676 (0.951) for a private-sidecar ceiling
and 164/676 (0.243) for a checker-preserving predicate oracle, confirming that
predicate preservation alone is insufficient for the reader.

\subsection{Exact-cost query signal and general public-input selection}
\label{app:query-signal-sensitivity}
\label{app:general-public-selector}

\paragraph{Query signal at identical realized cost.}
To isolate lexical query signal on the 30 clusters, we stratify top-level
FullTrace atoms by object kind, byte increment, and leaf count and fix
per-stratum counts via a query-blind seeded allocation across five budgets (20
seeds; auditor always sees the query). All 6,000 query-enabled vs.\
query-masked pairs match identically in realized view bytes, leaves, and packet
bytes (full-cap trigram: 5,822.0 bytes, 100.7 leaves, 9,632.9 packet bytes).
Using paired whole-cluster bootstrap draws (10,000 draws with a fixed seed),
Table~\ref{tab:query-signal-sensitivity} shows modest full-cap query gains of
$+0.037$ for trigram ($0.220 \to 0.256$; per-source 0.030 tau, 0.000
PrivacyLens, 0.081 TRAIL) and $+0.044$ for BM25 (an unrestricted shared-cap
trigram ranker reaches 0.384 support using 143.5 fewer bytes and 9.9 fewer
leaves).

\begin{table*}[t]
\centering
\footnotesize
\renewcommand{\arraystretch}{1.16}
\setlength{\tabcolsep}{8pt}
\caption{\textbf{Query signal at identical realized cost.}
CostStratifiedQueryLexical minus MaskedQuery on the same atoms and
query-independent caps. Each entry reports a delta with a 95\% interval.}
\label{tab:query-signal-sensitivity}
\begin{tabular}{@{}>{\TabL}llccc<{\TabR}@{}}
\crule{\toprule}{}{TableHeader}
\rowcolor{TableHeader}
Ranker & Budget & $\Delta S$ \ci{[95\% CI]} & $\Delta A$ \ci{[95\% CI]} & $\Delta C$ \ci{[95\% CI]} \\
\crule{\midrule}{TableHeader}{}
Character trigram & 0.00 & 0.000 \ci{[0.000, 0.000]} & 0.000 \ci{[0.000, 0.000]} & 0.000 \ci{[0.000, 0.000]} \\
 & 0.25 & 0.013 \ci{[0.006, 0.019]} & 0.011 \ci{[0.006, 0.017]} & 0.013 \ci{[0.006, 0.019]} \\
 & 0.50 & 0.023 \ci{[0.011, 0.034]} & 0.023 \ci{[0.011, 0.034]} & 0.023 \ci{[0.011, 0.034]} \\
 & 0.75 & 0.034 \ci{[0.019, 0.048]} & 0.029 \ci{[0.015, 0.044]} & 0.034 \ci{[0.019, 0.048]} \\
 & 1.00 & 0.037 \ci{[0.020, 0.055]} & 0.032 \ci{[0.016, 0.048]} & 0.037 \ci{[0.020, 0.055]} \\
\addlinespace[0.5em]
BM25 & 0.00 & 0.000 \ci{[0.000, 0.000]} & 0.000 \ci{[0.000, 0.000]} & 0.000 \ci{[0.000, 0.000]} \\
 & 0.25 & 0.014 \ci{[0.007, 0.021]} & 0.012 \ci{[0.006, 0.019]} & 0.014 \ci{[0.007, 0.021]} \\
 & 0.50 & 0.025 \ci{[0.014, 0.036]} & 0.025 \ci{[0.014, 0.036]} & 0.025 \ci{[0.014, 0.036]} \\
 & 0.75 & 0.036 \ci{[0.021, 0.051]} & 0.032 \ci{[0.017, 0.046]} & 0.036 \ci{[0.021, 0.051]} \\
 & 1.00 & 0.044 \ci{[0.027, 0.063]} & 0.037 \ci{[0.021, 0.053]} & 0.044 \ci{[0.027, 0.063]} \\
\bottomrule
\end{tabular}\par
\vspace{0.45em}
\parbox{0.75\textwidth}{\footnotesize\raggedright
$S$: full correctness-and-grounding support; $A$: reference answerability;
$C$: answered accuracy credit over all claims. Paired arms match identically in
view bytes, leaves, and packet bytes (20 seeds averaged within cluster; 10,000
paired whole-cluster bootstrap draws, equal-source weighting; deterministic).}
\end{table*}

\paragraph{General public-input LLM selector.}
Extending Section~\ref{sec:res-auto}, prompts were built on synthetic fixtures
without tuning on benchmark outcomes. GPT-6 Astra (ultra, Codex CLI 0.161.0)
ran selection and auditing in separate fresh tool-free processes (one ranking
per cluster reused at 50\% and 100\% optional capacity; 180 audited packets in
60 batches of three across the three substantive selectors; all 30 selector
calls, 60 auditor calls, and 420 views passed schema, zero-tool, and budget
checks). Table~\ref{tab:general-public-selector} reports exact costs and scores
(10,000 paired whole-cluster draws with a fixed seed): general selection beats
lexical by 0.417 / 0.492 and roster-first by 0.377 / 0.133 at half / full
capacity (all 95\% CIs strictly above zero), producing distinct views (0/30
match lexical; only 1/30 and 0/30 match roster-first).

\begin{table*}[t]
\centering
\footnotesize
\renewcommand{\arraystretch}{1.12}
\setlength{\tabcolsep}{8pt}
\caption{\textbf{General public-input selection on 30 frozen natural clusters
and 125 claims.} Exposure and support under half- and full-capacity external
disclosure caps.}
\label{tab:general-public-selector}
\begin{tabular}{@{}>{\TabL}llrrrc<{\TabR}@{}}
\crule{\toprule}{}{TableHeader}
\rowcolor{TableHeader}
Capacity & Selector & View bytes & Leaves & Rule $S$ & GPT-6 Astra $S/O$ \\
\crule{\midrule}{TableHeader}{TableAccent}
\rowcolor{TableAccent}
0.5 & General LLM & 3,480.5 & 60.4 & 0.820 & 0.793 / 0.058 \\
 & Trigram & 3,396.9 & 47.2 & 0.327 & 0.377 / 0.066 \\
 & Roster-first & 3,108.9 & 62.3 & 0.472 & 0.417 / 0.000 \\
 & Seeded random & 3,548.7 & 52.5 & 0.077 & --- \\
 & Native reference & 2,397.5 & 26.2 & 0.833 & --- \\
\addlinespace[3pt]
\rowcolor{TableAccent}
1.0 & General LLM & 5,894.0 & 103.6 & 0.926 & 0.926 / 0.000 \\
 & Trigram & 5,816.4 & 85.3 & 0.384 & 0.434 / 0.168 \\
 & Roster-first & 5,787.0 & 130.4 & 0.792 & 0.792 / 0.000 \\
 & Seeded random & 5,946.8 & 96.6 & 0.200 & --- \\
 & Native reference & 2,420.4 & 26.5 & 0.852 & --- \\
\bottomrule
\end{tabular}
\vspace{0.4em}
\parbox{0.76\textwidth}{\footnotesize\raggedright
Unweighted per-packet mean costs and equal-source cluster-mean rates (random
averages three seeds; native reference is rule-only with nested-field atoms;
dashes mark un-audited rows). Paired General LLM support gains (95\% CI) over
trigram / roster-first: $+0.417$ [0.310, 0.512] / $+0.377$ [0.328, 0.448] at
0.5 capacity, and $+0.492$ [0.396, 0.581] / $+0.133$ [0.078, 0.188] at 1.0
capacity.}
\end{table*}

\begin{table*}[t]
\centering
\footnotesize
\setlength{\tabcolsep}{7pt}
\renewcommand{\arraystretch}{1.14}
\caption{\textbf{Counterfactual auditor diagnostic.} Preregistered GPT-5.6 Sol
(ultra) evaluation on 30 truth-flipped FullTrace pairs.}
\label{tab:counterfactual-model-auditor}
\begin{tabular}{@{}>{\TabL}lccc<{\TabR}@{}}
\crule{\toprule}{}{TableHeader}
\rowcolor{TableHeader}
Metric & Natural & Intervention & Paired \\
\crule{\midrule}{TableHeader}{}
\addlinespace[0.2em]
Clusters & 30 & 30 & 30 \\
\addlinespace[2pt]
Supported & 0.867 \ci{[0.733, 0.967]} & 0.467 \ci{[0.300, 0.633]} & --- \\
\addlinespace[1.5pt]
Overclaim & 0.133 \ci{[0.033, 0.267]} & 0.533 \ci{[0.367, 0.700]} & --- \\
\addlinespace[1.5pt]
Pair robust. & --- & --- & 0.433 \ci{[0.267, 0.600]} \\
\addlinespace[1.5pt]
Pair overclaim & --- & --- & 0.567 \ci{[0.400, 0.733]} \\
\addlinespace[1.5pt]
Utility & 0.867 \ci{[0.733, 0.967]} & 0.467 \ci{[0.300, 0.633]} & 0.667 \ci{[0.550, 0.783]} \\
\bottomrule
\end{tabular}
\par\vspace{0.4em}
\parbox{0.61\textwidth}{\footnotesize\raggedright
Support denotes full answer-level contract credit (40/60 answers; both members
in 13/30 pairs). All 60 verdicts match compiled truth; 14 full-credit answers
use permitted citation-free global-absence judgments. Intervals resample whole
natural clusters. Truth is checker-compiled, and a single pass per packet does
not estimate model-sampling variance.}
\end{table*}

\subsection{Counterfactual model-auditor diagnostic}
\label{app:counterfactual}

Table~\ref{tab:counterfactual-model-auditor} reports the preregistered 30-pair
GPT-5.6 Sol FullTrace diagnostic (drawn from 465 context-separated pairs across
59 contexts; natural truth 28 satisfied / 2 violated, flipped to 2 / 28). All
60 verdicts match compiled truth (1.0 flip accuracy), yet 20 answers (17
violated, three satisfied) receive zero credit and only 13/30 pairs earn full
credit on both members. Of 40 full-credit answers, 26 cite valid evidence and
14 use the permitted citation-free global-absence allowance on FullTrace (which
requires completeness verification on partial views). Of 20 zero-credit
answers, 16 contain 19 rejected citations to visible fields or edges violating
a role, path, or edge-binding rule, and four omit required citations to an
altered sensitive value differing by one character. Because this scorer checks
strict role, path, and exact value binding (unlike the primary TRAIL proxy),
grounding rates are not directly comparable across studies; truth is
checker-compiled and sampled once per packet.

\section{Execution and Source Terms}
\label{app:disclosures}

\begin{table*}[t]
\centering
\footnotesize
\setlength{\tabcolsep}{3.75pt}
\renewcommand{\arraystretch}{1.04}
\caption{\textbf{Source licenses, subsets used, and author-documented
personal-data status.} Upstream licensing terms and provenance across all six
compiled corpora.}
\label{tab:licenses}
\begin{tabular}{@{}>{\TabL}>{\centering\arraybackslash}p{5pt}
                >{\raggedright\arraybackslash}p{\dimexpr0.24\textwidth-6pt\relax}
                >{\raggedright\arraybackslash}p{\dimexpr0.24\textwidth-12pt\relax}
                >{\raggedright\arraybackslash}p{\dimexpr0.30\textwidth-12pt\relax}
                >{\raggedright\arraybackslash}p{\dimexpr0.22\textwidth-5pt\relax}<{\TabR}@{}}
\crule{\toprule}{}{TableHeader}
\rowcolor{TableHeader}
\# & Source & License & Subset used & Personal data \\
\crule{\midrule}{TableHeader}{}
1 & tau2-bench airline (tasks from tau-bench) & MIT & 55 episodes, 50 tasks, 1 result file & simulated users \\
\addlinespace[1.5pt]
2 & tau2-bench retail/telecom & MIT & 41 episodes, 3 of 26 result files & simulated users \\
\addlinespace[1.5pt]
3 & PrivacyLens & data CC BY; code MIT & 123 of 493 records & LLM-generated; no PII reported \\
\addlinespace[1.5pt]
4 & TRAIL (GitHub) & MIT (HF copy gated) & 9 of 148 traces & agent runs; no PII reported \\
\addlinespace[1.5pt]
5 & ExCyTIn-Bench & code MIT; data CDLA-P-2.0 or MIT & 5 questions, 1 incident & synthetic \\
\addlinespace[1.5pt]
6 & MANTRA & CC BY 4.0 & 2 of 63 cabin-safety cases & fictional entities \\
\bottomrule
\end{tabular}
\end{table*}

\subsection{Auditor execution and excluded condition}
\label{app:execution}

Primary and full-cap control evaluations ran via subscription CLIs without
custom sampling controls: \texttt{gpt-5.6-sol} (ultra effort) via \texttt{codex
exec} (Codex CLI 0.144.1) and \texttt{claude-opus-5} (max effort) via Claude
Code 2.1.293, each across two isolated runs per cell on identical public
packets and three-layer prompts (wrapper, batch prompt, and adapter packet
instruction). Each call processed one source--policy batch (12 tau airline, 9
PrivacyLens, or 9 TRAIL packets) in a fresh empty directory with persistence,
fallback models, custom system prompts, and tools disabled (Claude Code tools,
MCP, settings, and slash commands off; Codex in a read-only sandbox with
event-stream verification confirming zero tool use). Every GPT-5.6 Sol batch
and all 54 Claude Opus 5 research calls (six cells, 540 packets, 2,250 claim
responses, excluding one synthetic preflight) passed transport, schema,
coverage, and zero-tool checks on the first attempt; raw responses, hashes, and
receipts are archived.

\paragraph{Excluded local model.}
\label{app:runs-not-reported}
A preregistered local Qwen2.5-32B-Instruct (4-bit MLX, six runs) condition
returned only 510 of 720 rows (29/72 valid batches; 0 TRAIL fixed-view batches)
and underwent a post-preregistration harness change, so it was excluded from
accuracy comparisons.

\subsection{Source licenses and personal-data provenance}
\label{app:licenses}

Table~\ref{tab:licenses} summarizes upstream licenses, pinned subsets, and
author-documented personal-data provenance across all six corpora (preserving
ExCyTIn-Bench's upstream discrepancy between CDLA-Permissive-2.0 on its dataset
card and MIT in its transparency note). The public supplement releases packets,
claim templates, scorers, and aggregates while keeping raw upstream files and
reconstructed witnesses researcher-side under each source's original
attribution and terms. To respect upstream restrictions, we compile TRAIL from
its ungated GitHub release (hashing task, model, and tool text) and omit
third-party manual text from MANTRA packets.

\end{document}